\PassOptionsToPackage{dvipsnames,table}{xcolor}
\documentclass[10pt,twocolumn,letterpaper]{article}
\pdfoutput=1
\usepackage{arxiv_preprint}
\usepackage[T1]{fontenc}
\usepackage{iftex}
\ifPDFTeX\usepackage[utf8]{inputenc}\fi
\usepackage{amsmath,amssymb,mathtools}
\usepackage{fix-cm}
\usepackage{array,multirow,tabularx,longtable}
\usepackage{algorithm,algpseudocode}
\usepackage{microtype}
\usepackage{float}
\usepackage{placeins}
\usepackage{listings}
\definecolor{dsrblue}{HTML}{2763A0}
\definecolor{dsrgreen}{HTML}{2B8C68}
\definecolor{dsrorange}{HTML}{C77A32}
\definecolor{dsrpurple}{HTML}{7656A4}
\definecolor{dsrlight}{HTML}{EDF3F8}
\usepackage[pagebackref,breaklinks,colorlinks,allcolors=arxivaccent]{hyperref}
\hypersetup{
  pdftitle={SCAR: Stage-Contracted Adaptation and Refinement of Executable Code Policies for Robot Manipulation},
  pdfauthor={Zhifeng Rao, Xiaoyu Guo, Bo Ren, Zhen Tian, Min Wang, Mingkai Zheng}
}
\usepackage[capitalize,nameinlink,noabbrev]{cleveref}
\makeatletter
\providecommand{\theHALG@line}{}
\renewcommand{\theHALG@line}{\thealgorithm.\arabic{ALG@line}}
\makeatother
\crefname{algorithm}{Algorithm}{Algorithms}
\newcommand{\C}{\mathcal C}
\newcommand{\M}{\mathcal M}
\newcommand{\E}{\mathcal E}
\newcommand{\R}{\mathcal R}

\title{SCAR: Stage-Contracted Adaptation and Refinement\\of Executable Code Policies for Robot Manipulation}
\shorttitle{SCAR: Stage-Contracted Adaptation and Refinement of Executable Code Policies}

\author{%
  Zhifeng Rao$^{*\,1,2}$\quad
  Xiaoyu Guo$^{*\,3,4}$\quad
  Bo Ren$^{*\,5}$\quad
  Zhen Tian$^{6}$\quad
  Min Wang$^{3}$\quad
  Mingkai Zheng$^{\dagger\,1}$%
}

\affiliations{%
  $^{1}$Southern University of Science and Technology \qquad
  $^{2}$Galileo\\
  $^{3}$South China University of Technology \qquad
  $^{4}$Peng Cheng Laboratory\\
  $^{5}$Shanghai Jiao Tong University\\
  $^{6}$Guangdong Laboratory of Artificial Intelligence and Digital Economy (SZ)%
}

\authornotes{%
  $^{*}$Equal contribution.\qquad
  $^{\dagger}$Corresponding author: Mingkai Zheng (\href{mailto:zhengmk@sustech.edu.cn}{\texttt{zhengmk@sustech.edu.cn}}).%
}

\arxivabstract{%
Executable code policies offer a transparent representation for robot manipulation, yet multi-stage tasks often fail when an action completes locally while leaving the physical workspace unready for the next step. We introduce \textbf{SCAR}, a framework that combines stage contracts with feedback-driven policy adaptation and refinement across simulation, physical hardware, and trajectory generation. SCAR binds manipulation skills to typed interfaces and state predicates in a central registry. In its stage-ready runtime, stage transitions are governed by \emph{typed receipts} that certify completed subgoals and \emph{fresh-state checks} that verify gripper availability, object ownership, and scene stability before the next stage begins. An \emph{episode ledger} tracks verified progress and remaining resource budgets, allowing the agent to cancel blocked tails and replan directly from the current scene without resetting completed work. Across 6,300 initial episodes in RoboDojo-Sim spanning five capability dimensions and three random seeds, targeted skill and prompt refinement with selective near-success restart increases macro success from 34.37\% to 36.12\% (+111 successful episodes) and achieves the highest Precision success rate (35.83\%) among the compared methods. On a dual-arm Cobot Magic robot, visual-feedback code generation improves task completion from 0/10 to 8/10 unassisted trials following human-guided pre-evaluation refinement. Finally, we demonstrate that SCAR can distill a single teleoperated demonstration into a layout-parameterized trajectory generator through offline scene reasoning, producing trajectories used for downstream Vision-Language-Action (VLA) training.%
}

\begin{document}
\maketitle
% BEGIN SECTION: introduction
\section{Introduction}
Representing robot manipulation as executable code makes action sequences, object bindings, and control logic explicit~\cite{codeaspolicies,progprompt}. However, composing multi-stage manipulation programs exposes a fundamental gap between logical task order and physical workspace readiness. Consider tidying a cluttered desk: a robot must place a clock and a figurine at marked spots, set a mouse onto its pad, and then carry a keyboard with both arms. Even if the figurine reaches its target pose, the gripper may fail to release it cleanly—leaving one arm occupied and blocking the subsequent bimanual keyboard lift. A valid API call signature specifies how to invoke an action, and a local postcondition may confirm that an object reached its goal, yet neither guarantees that the physical environment satisfies the preconditions of the next stage. When execution stalls mid-task, restarting from scratch discards completed physical work, whereas blind continuation risks cascading collisions.

\begin{figure*}[t]
\centering\includegraphics[width=.80\textwidth]{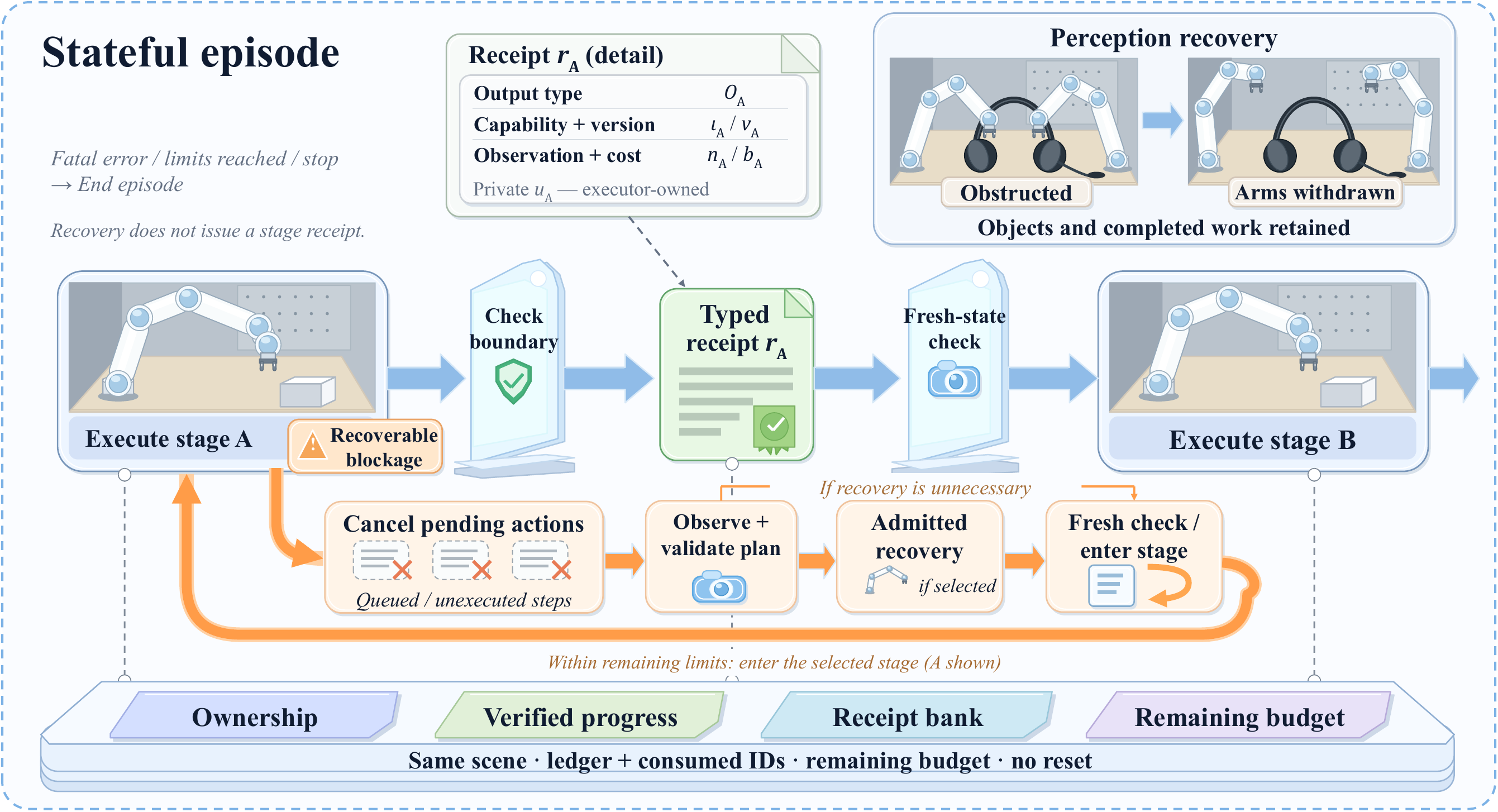}
\caption{\textbf{Stage handoff and state-preserving continuation.} A verified boundary produces a typed receipt; the successor checks fresh state. Recoverable blockage cancels pending actions and triggers replanning from the retained scene, ledger, receipts, and budget. Recovery issues no stage receipt.}
\label{fig:overview}
\end{figure*}

Recent advances in generalist robot policies~\cite{rt1,rt2,octo,openvla,pi0,pi05} scale skill coverage from large demonstration datasets, while language-model agents interleave reasoning, actions, and observations~\cite{saycan,innermonologue,react}, and self-evolving coding systems~\cite{etm,racap,recursia} iteratively refine executable skills from environmental feedback. Bridging these paradigms requires an execution substrate that treats physical handoffs as first-class contracts and preserves state across interruptions.

We present \textbf{SCAR}, a framework that structures robot manipulation around \emph{stage contracts} and feedback-driven code-policy adaptation and refinement. SCAR organizes recurring manipulation behaviors—grasping, transport, placement, insertion, and bimanual coordination—in a capability registry that pairs executable code with versioned interfaces, skill aliases, and state predicates. During execution, SCAR decouples stage verification from successor admission through three mechanisms (Fig.~\ref{fig:overview}):
\begin{itemize}
    \item \textbf{Typed Receipts:} Upon completing a stage, the executor verifies postconditions over three consecutive observations and issues a typed receipt encoding the output contract, capability version, physical step cost, and continuation payload. An action that meets its geometric target while still holding an object fails boundary verification and receives no receipt.
    \item \textbf{Fresh-State Admission:} Before launching a subsequent stage, the supervisor checks both type compatibility against the predecessor's receipt and real-time physical predicates—confirming empty object ownership, expected gripper states, and support stability.
    \item \textbf{Episode Ledger \& State-Preserving Replanning:} A persistent ledger records object ownership, verified receipts, and consumed budgets. When a recoverable blockage occurs, SCAR cancels pending actions and the unexecuted plan tail and replans from the current scene, preserving completed subgoals without wasting budget on finished stages.
\end{itemize}

SCAR operates across distinct refinement loops tailored to the deployment setting. Within a simulation episode, the agent dynamically replans around recoverable blockages using fixed capability implementations; across episodes, it diagnoses near-success failures from execution traces to refine implicated skills and prompts for a single bounded restart. On physical hardware, the agent iteratively synthesizes code policies from real-time visual feedback. For offline data generation, it abstracts a single teleoperated demonstration into a layout-parameterized program and refines candidate trajectories via 3D scene reasoning.

We validate SCAR across simulation benchmarks, real-world dual-arm manipulation, and offline trajectory generation. On RoboDojo-Sim~\cite{robodojo} (6,300 initial episodes across 54 task configurations, five capability dimensions, and three seeds), failure-guided refinement and selective restart lift macro success rate from 34.37\% to 36.12\% (+111 successes), setting the highest Precision success rate (35.83\%) in the leaderboard comparison alongside 56.00\% on Memory tasks. On a physical Cobot Magic dual-arm platform, visual-feedback code execution achieves 8/10 unassisted successes on a multi-step drawer rearrangement task, up from 0/10 prior to refinement. Qualitative trials across cloth folding, bimanual holder packing, and threaded-part assembly further illustrate the physical dependencies addressed by typed handoffs, including deformable geometry and persistent dual-arm support, while trajectories generated from a single demonstration are used to train an autonomous Vision-Language-Action (VLA) policy.

Our main contributions are summarized as follows:
\begin{enumerate}
\item \textbf{Stage-Ready Execution Contracts:} An execution interface combining typed receipts, fresh-state admission checks, and an episode ledger to enforce physical readiness across stage handoffs and enable state-preserving replanning after interruptions.
\item \textbf{Multi-Setting Code-Policy Refinement:} An agent-driven framework that adapts executable manipulation programs using execution traces in simulation, visual feedback on physical hardware, and offline spatial reasoning for layout-conditioned trajectory synthesis.
\item \textbf{Empirical Validation:} Quantitative evaluation across 6,300 RoboDojo-Sim episodes demonstrating leading Precision performance in the leaderboard comparison, unassisted real-world validation on a dual-arm Cobot Magic robot, and end-to-end trajectory generation for downstream VLA policy training.
\end{enumerate}
% END SECTION: introduction

% BEGIN SECTION: related_work
\section{Related Work}
\paragraph{Programmatic and Generalist Manipulation Policies.}
Generalist policies learn visuomotor control from large-scale demonstrations through model and data scaling~\cite{rt1,rt2,octo,openvla,pi0,pi05}. EWAM~\cite{ewam} integrates semantic, predictive visual, and action representations through asymmetric attention, with specialization emerging across network depth. Programmatic approaches expose interpretable task structure through executable operations. Code as Policies and ProgPrompt generate programs over robot and perception APIs~\cite{codeaspolicies,progprompt}; VoxPoser composes language-grounded spatial fields~\cite{voxposer}; and TidyBot combines planning with perception for household rearrangement~\cite{tidybot}. Composing these operations into long-horizon workflows requires verifying that each step leaves the workspace ready for its successor. SCAR makes these handoffs explicit: typed receipts certify completed subgoals, and fresh-state predicates check physical preconditions before subsequent code executes. Code specifies actions; contracts govern their composition.

\paragraph{Closed-Loop Feedback and Interruption Recovery.}
Interactive agent frameworks interleave reasoning with action execution and environmental observation~\cite{react}. In robotics, SayCan grounds high-level skill selection in learned affordances~\cite{saycan}, Inner Monologue incorporates closed-loop perceptual feedback into planning~\cite{innermonologue}, and behavior trees structure reactive fallback transitions~\cite{behaviortrees}. RePO-VLA~\cite{repo_vla} learns corrective behavior from success, failure, and recovery trajectories using progress-aware supervision and value-conditioned refinement. Complementary advances in world models and embodied memory track evolving scene states over extended horizons~\cite{dworld,betamem}. For interrupted code policies, observations provide current geometry and object locations, while execution history records accepted subgoals, verified transitions, and consumed resources. SCAR combines these sources through fresh-state checks, typed receipts, and an episode ledger to replan unfinished actions in the context of completed work and the remaining budget.

\paragraph{Self-Improving Coding Agents.}
Recent agents accumulate reusable skill libraries or revise policies across trials using execution feedback, as seen in Voyager~\cite{voyager}, Reflexion~\cite{reflexion}, self-adapting language models~\cite{seal}, and open-ended agent evolution~\cite{dgm}, building on broader foundations in meta-learning~\cite{learningtolearn,maml}. Most closely related to our work are self-evolving programmatic systems: Recursia co-evolves shared stacks of tools, handoffs, and verifiers~\cite{recursia}; RACaP refines typed policy APIs, planning harnesses, and memory under matched resource budgets~\cite{racap}; and Hyperagents unify task execution and self-improvement within a single editable codebase~\cite{hyperagents}. Table~\ref{tab:positioning} contrasts their representations with SCAR. SCAR focuses on physical stage readiness during runtime execution and connects trace-driven skill refinement with bounded restart and layout-parameterized trajectory generation.

\begin{table}[t]
\centering\footnotesize
\caption{Executable representations and interface state in closely related systems.}
\label{tab:positioning}
\setlength{\tabcolsep}{2pt}
\begin{tabular}{@{}>{\raggedright\arraybackslash}p{.21\columnwidth}>{\raggedright\arraybackslash}p{.34\columnwidth}>{\raggedright\arraybackslash}p{.40\columnwidth}@{}}
\toprule
System & Executable representation & Interface or retained state\\
\midrule
Recursia~\cite{recursia} & Shared tools, skills, and execution stack & Contracts, handoffs, and verifiers\\
RACaP~\cite{racap} & Typed Policy APIs and planning harness & API signatures and experience memory\\
Hyperagents \cite{hyperagents} & Task agent and improver in one program & Editable task-solving and improvement code\\
SCAR & Registered code policies and staged plans & Typed receipts, fresh-state admission, and episode ledger\\
\bottomrule
\end{tabular}
\end{table}
% END SECTION: related_work

\begin{figure*}[t]
\centering\includegraphics[width=.73\textwidth]{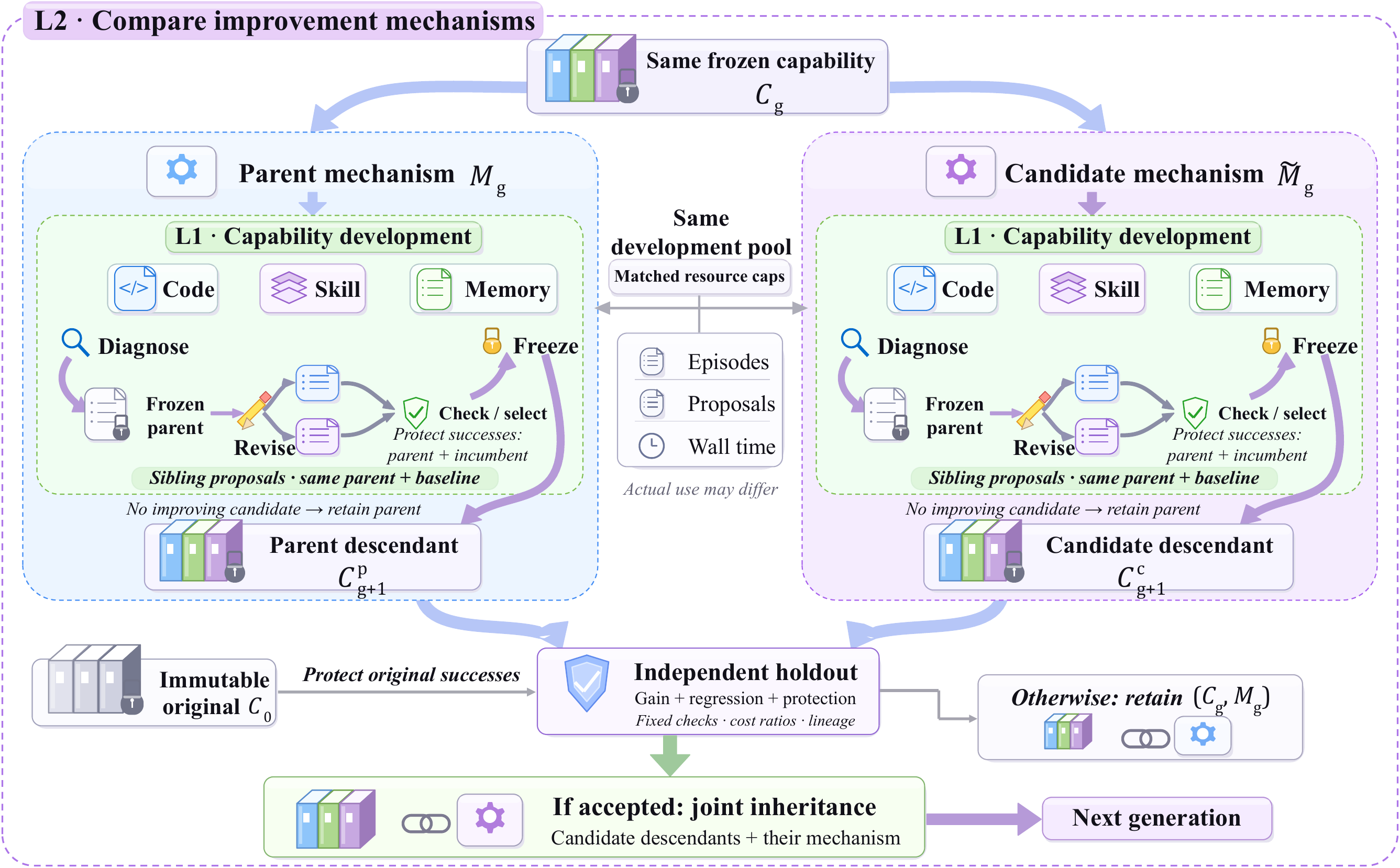}
\caption{\textbf{Capability development and mechanism selection.} L1 revises executable capabilities. L2 compares mechanisms through descendants developed from the same frozen capabilities under matched caps. Independent holdout, success-protection, and lineage checks govern joint inheritance.}
\label{fig:recursive}
\end{figure*}

\section{Method}\label{sec:method}
SCAR structures code-policy design and refinement around three core components: a capability registry with typed contracts (Section~\ref{sec:formulation}), a runtime execution engine enforcing stage readiness and state-preserving recovery (Section~\ref{sec:composition}), and a feedback-guided restart loop (Section~\ref{sec:restart}). Figure~\ref{fig:overview} illustrates the runtime execution flow, while Section~\ref{sec:revision} outlines the hierarchical capability and mechanism evolution protocols detailed in Appendices~\ref{app:capability-evolution} and~\ref{app:meta-evolution}.

\subsection{Registered Capabilities and Their Contracts}\label{sec:formulation}
The capability registry stores executable code policies and skill bindings for recurring manipulation primitives, including grasping, transport, placement, insertion, and coordinated bimanual motion. Each capability $c$ is formally defined as a tuple $(\iota,v,e,I_c,O_c,\phi_c,\beta_c)$ specifying its unique handle, version, executor binding, input and output contract types, state predicates, and resource metadata. A code policy supplies executable manipulation behavior, while a skill exposes this implementation through a stable invocation alias.

Capabilities serve three distinct execution roles. A \emph{whole policy} runs as a standalone, terminal program from the initial workspace boundary. A \emph{verified stage} establishes a modular subgoal whose boundary verification unlocks downstream steps. A \emph{recovery} restores a required precondition, such as clearing visual occlusion or retracting a gripper, without advancing task progress. Typed input and output interfaces ($I_c,O_c$) declare which verified predecessor output each stage consumes.

In simulation, registered implementations remain frozen within an episode and are revised strictly between episodes. Refinement proposals update policy source code, skill bindings, or structured memory based on diagnostic traces, and candidate revisions must pass verification before replacing accepted versions (Section~\ref{sec:revision}). Strategy and proposal models operate with fixed weights: runtime planning selects among registered calls, whereas offline refinement upgrades the underlying implementations for future episodes.

\begin{algorithm}[t]
\caption{Stage-ready execution and restart}
\label{alg:dsr}
\small
\begin{algorithmic}[1]
\Require Task $q$, eligible capabilities $\C$, physical budget $B$
\State Initialize ledger $h$, receipts $\R$, consumed IDs, and plan tail $T$
\While{execution is permitted and budget remains}
  \If{$T$ is empty}
    \State Observe; propose and admit $T$ using $(q,o,h,\R,\C,B)$
    \If{the decision is stop} \State terminate \EndIf
  \EndIf
  \State Pop $j$ from $T$; resolve its required predecessor receipt
  \State Check required type $O_i=I_j$, fresh state, and budget
  \If{checks pass}
    \State Execute $j$; verify its boundary over three fresh observations
  \EndIf
  \If{a fatal condition occurs} \State terminate
  \ElsIf{a recoverable check or execution failure occurs}
    \State Cancel pending work and $T$; record failure; retain state
  \ElsIf{a stage boundary is verified}
    \State Store $r_j$ (Eq.~\ref{eq:receipt}); continue the accepted tail
  \EndIf
\EndWhile
\State Evaluate native success independently
\If{selected as an unsuccessful near-success case}
  \State Refine implicated skills and prompt using failure evidence
  \State Restart once from the initial state; evaluate native success
\EndIf
\end{algorithmic}
\end{algorithm}

% BEGIN GENERATED TABLE: leaderboard
\begin{table*}[t]
\centering
\caption{RoboDojo-Sim Score / SR ($\uparrow$). Model citations identify the compared methods; public values are from the official leaderboard~\cite{leaderboard}, dated 17 October 2026 and retrieved 20 October. Rows follow the chronology in Appendix~\ref{app:evaluation}. SCAR code-policy rows report before and after failure restart from \texttt{task\_accuracy.json}, over seeds 0, 1, and 2 and 6,300 initial episodes. Bold/underline mark best/second-best values across all rows.}
\label{tab:leaderboard}
\fontsize{9}{10.5}\selectfont
\begin{tabular*}{\textwidth}{@{\extracolsep{\fill}}lrrrrrr@{}}
\toprule
Model & Gen. & Prec. & Long. & Mem. & Open & Avg. \\
\midrule
$\pi_{0.5}$ (Pi-05)~\cite{pi05} & 13.38 / 8.17 & 12.40 / 5.50 & 23.54 / 14.67 & 5.89 / 4.67 & 1.98 / 1.67 & 11.44 / 6.93 \\
GPT-6-Astra~\cite{astra_policy} & 33.36 / 30.50 & 12.65 / 4.00 & 21.45 / 8.25 & 43.04 / 38.67 & 34.36 / 31.00 & 28.97 / 22.48 \\
Liber-0 Preview~\cite{liber_preview} & 24.99 / 18.61 & 38.28 / 33.17 & 45.98 / 33.17 & 37.77 / 37.33 & 6.68 / 5.33 & 30.74 / 25.52 \\
Liber-0 Lite~\cite{liber_lite} & 25.36 / 19.11 & 36.60 / 31.08 & 45.50 / 32.92 & 35.68 / 35.44 & 3.06 / 2.58 & 29.24 / 24.23 \\
Simate-beta~\cite{simate_beta} & 35.09 / 27.95 & 34.35 / 26.92 & \textbf{57.84} / \textbf{43.42} & 33.33 / 33.00 & 9.12 / 8.50 & 33.95 / 27.96 \\
InternW0-$\Delta$~\cite{internwodelta} & 30.09 / 22.78 & 31.98 / 23.25 & 46.29 / 29.33 & 34.67 / 34.00 & 10.84 / 10.17 & 30.77 / 23.91 \\
PhysicalRSI~\cite{physicalrsi} & 21.30 / 15.62 & 38.05 / 32.50 & 46.37 / \underline{37.33} & 46.74 / 46.56 & 28.88 / 24.92 & 36.27 / 31.38 \\
VPP2-Preview~\cite{vpp2} & 31.34 / 24.62 & 33.75 / 25.58 & 35.31 / 22.17 & 50.78 / 50.33 & 5.83 / 5.42 & 31.40 / 25.62 \\
Awomo-0.5~\cite{awomo05} & 30.31 / 23.84 & 39.65 / 33.50 & 40.36 / 26.75 & 42.27 / 41.22 & 24.09 / 22.92 & 35.34 / 29.64 \\
Rex-M1 Preview~\cite{rexm1} & 34.05 / 26.05 & 32.82 / 23.83 & 46.89 / 33.00 & 48.53 / 48.22 & 6.67 / 6.08 & 33.79 / 27.44 \\
VPP2~\cite{vpp2} & \underline{36.38} / 29.50 & \textbf{43.03} / \underline{35.17} & \underline{56.28} / 37.00 & 56.01 / 55.56 & 4.61 / 4.08 & 39.26 / 32.26 \\
EmbodiedEvo~\cite{embodiedevo} & 35.22 / \underline{30.83} & 25.15 / 16.25 & 33.83 / 21.75 & \textbf{79.40} / \textbf{76.67} & \textbf{51.81} / \textbf{49.25} & \underline{45.08} / \underline{38.95} \\
WorldScape-R$^2$SI~\cite{worldscape_r2si} & \textbf{42.95} / \textbf{35.83} & 23.51 / 15.50 & 51.48 / 34.25 & \underline{65.78} / \underline{63.67} & \underline{49.16} / \underline{47.50} & \textbf{46.58} / \textbf{39.35} \\
\midrule
\rowcolor{blue!5} SCAR (before restart) & 25.17 / 19.67 & 39.50 / 34.00 & 40.17 / 34.67 & 59.61 / 54.11 & 34.92 / 29.42 & 39.87 / 34.37 \\
\rowcolor{blue!5} SCAR (after restart) & 26.88 / 21.67 & \underline{42.08} / \textbf{35.83} & 42.73 / 36.42 & 62.22 / 56.00 & 36.82 / 30.67 & 42.14 / 36.12 \\
\bottomrule
\end{tabular*}
\end{table*}
% END GENERATED TABLE: leaderboard

\subsection{Stage Readiness and Handoff}\label{sec:composition}\label{sec:stateful}
At timestep $t$ of task $q$, the agent receives RGB images and robot proprioception $o_t$. The episode ledger $h_t$ tracks object identities, current ownership, verified progress, and action history; the receipt bank $\R_t$ stores certified stage transitions; and $B_t$ denotes the remaining physical step budget. Given the set of task-eligible capabilities $\C_{g,t}^{\mathrm{elig}}$, the strategy agent generates a structured execution plan:
\begin{equation}\label{eq:agent}
\pi_t=\mathcal A_\theta(q,o_t,h_t,\R_t,\C_{g,t}^{\mathrm{elig}},B_t).
\end{equation}
Before execution begins, a deterministic admission filter validates the plan's schema, capability bindings, stage ordering, step identifiers, interface contracts, and budget bounds, rejecting malformed plans immediately.

When a stage $i$ completes successfully, it emits a typed receipt:
\begin{equation}\label{eq:receipt}
r_i=(O_i,\iota_i,v_i,n_i,b_i,u_i),
\end{equation}
capturing the output type $O_i$, capability handle and version $(\iota_i,v_i)$, verification observation sequence $n_i$, consumed physical cost $b_i$, and an executor-owned continuation payload $u_i$. For the registered handoffs, issuing a receipt requires the stage postcondition, empty object ownership, and open grippers to hold consistently across three consecutive fresh observations. Decoupling receipt generation from stage execution allows independent validation: the downstream stage $j$ verifies type compatibility ($O_i = I_j$), while the admission supervisor independently inspects the physical scene.

Fresh-state admission re-evaluates physical readiness right at the successor's execution boundary. Before stage $j$ starts, the supervisor confirms that no unintended object is held, both grippers match $j$'s expected initial state, target support surfaces remain stable, and consecutive observations agree. For instance, if a placement stage moves an object to its target but fails to open the gripper, it fails boundary verification and receives no receipt. Even after a valid receipt is issued—such as \texttt{insert\_slices} emitting \texttt{toast.inserted/v1}—the subsequent \texttt{finish\_lever} stage still verifies live gripper and scene states before acting (see Appendix~\ref{app:contracts} for full predicate tolerances). Type matching thus establishes logical dependency without substituting for physical verification. An unmet fresh-state predicate blocks the successor and returns the failure to the planner before execution.

Once admitted, an accepted plan tail executes continuously without incurring extra planning calls. If a recoverable blockage occurs, the supervisor flushes queued motor commands and cancels the unexecuted plan tail, then queries the planner with the updated ledger and receipt bank. Because the physical scene, verified receipts, consumed step IDs, and spent budget remain intact, replanning builds directly on completed work. Identifiers in an accepted plan remain consumed even when its tail is canceled, so revised operations use fresh IDs. Cancellation also preserves the physical costs already incurred; it never replenishes the remaining budget. The new plan can invoke a recovery capability to restore a violated precondition under the same physical budget; crucially, recovery actions issue no stage receipts, keeping physical state restoration distinct from verified task progress. Execution terminates upon fatal errors, explicit stop decisions, or exhausted episode limits. This continuation preserves the scene within an attempt; the restart procedure below begins a separately counted attempt from the initial state.

\begin{figure}[t]
\centering\includegraphics[width=.90\columnwidth]{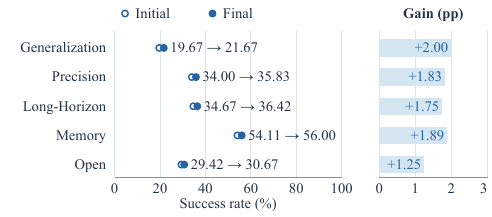}
\caption{\textbf{Per-dimension restart outcomes over three seeds.} Success rates are episode-weighted within dimensions; the right panel reports percentage-point gains.}
\label{fig:recovery}
\end{figure}

\begin{figure*}[t]
\centering\includegraphics[width=.85\textwidth]{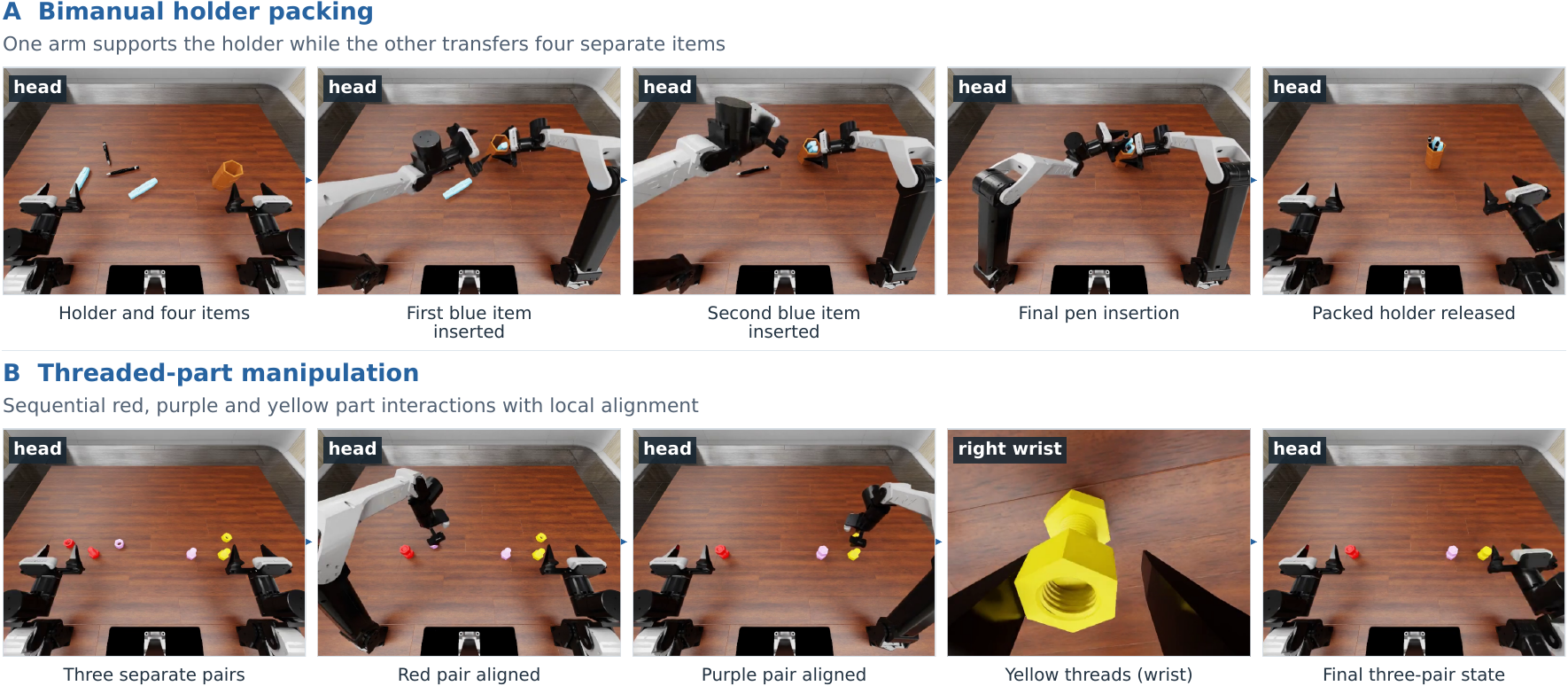}
\caption{\textbf{Persistent support and local contact geometry.} (A) Holder packing: one arm supports the holder while the other transfers four separate items, and the support is released only after the last insertion. (B) Threaded-part manipulation: sequential red, purple, and yellow pairs with local alignment; the fourth panel uses the right-wrist camera.}
\label{fig:contact-support}
\end{figure*}

\begin{figure*}[t]
\centering\includegraphics[width=.80\textwidth]{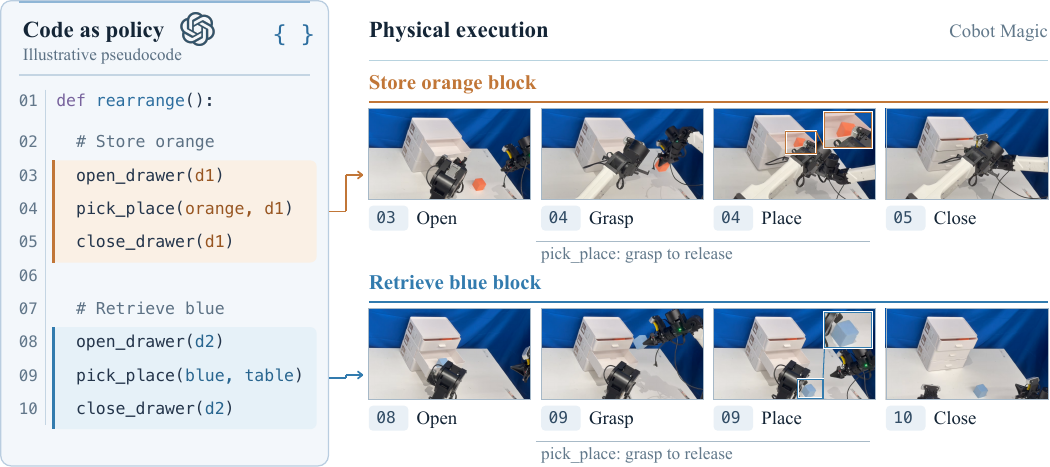}
\caption{\textbf{Visual-feedback code execution on Cobot Magic.} Frames show orange-block storage and blue-block retrieval. Badges reference illustrative pseudocode; \texttt{pick\_place} spans grasp and placement. Insets magnify marked regions of the same frame; the GPT symbol denotes code generation.}
\label{fig:real-cobot-demo}
\end{figure*}

\begin{figure*}[t]
\centering\includegraphics[width=.80\textwidth]{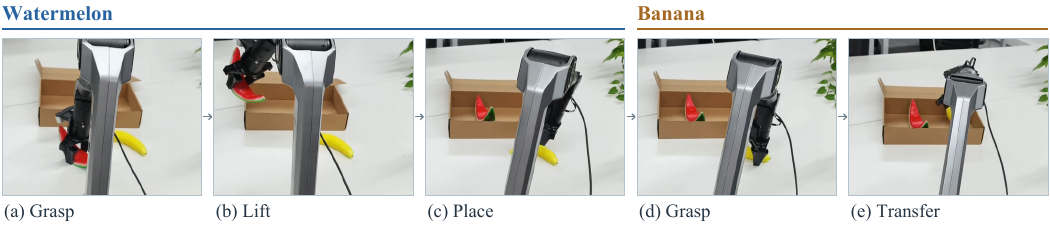}
\caption{\textbf{Downstream use of code-policy-generated trajectories.} A code policy derived from one teleoperated demonstration supplies trajectories for VLA training. Frames show the trained model autonomously placing a watermelon model in a box, then transferring a banana model.}
\label{fig:trajectory-generation}
\end{figure*}

\subsection{Near-Success Restart}\label{sec:restart}
When an initial episode ends without completing the task, SCAR evaluates whether the trajectory qualifies as a \emph{near-success} failure based on stage completion progress and diagnosed failure causes. Successful initial runs and unselected failures retain their original outcomes. For each selected near-success case, the agent uses recorded failure traces to refine the implicated skill implementations and tailor the execution prompt to address the specific bottleneck. The revised prompt targets the diagnosed failure, and the revised skill supplies the corresponding executable behavior. The system then executes at most one additional attempt from the initial state under the identical native task evaluator, bounding extra compute cost while keeping task definitions and checkers strictly untouched.

\subsection{Capability and Mechanism Revision}\label{sec:revision}\label{sec:l1}
Modifying a shared capability to fix one failure mode can inadvertently degrade performance on other tasks. To prevent regressions, our L1 capability-development protocol evaluates candidate revisions generated from the same frozen parent implementation and baseline feedback. Each evaluation case $x$ yields a native task outcome $u_x$ and registered Boolean safety/contract checks $v_{x,r}$, combined into a checked-success indicator $z_x=u_x\prod_r v_{x,r}$. A candidate replaces the incumbent policy only if it strictly increases total checked successes while preserving every native and checked success achieved by the parent and current incumbent case-by-case (ties retain the incumbent). Appendix~\ref{app:capability-evolution} details proposal boundaries and package materialization.

At the L2 meta-level, parent and candidate improvement mechanisms evolve the same frozen capability library under identical episode, proposal, and wall-time budgets (Fig.~\ref{fig:recursive}). Mechanisms can adjust failure-priority weights, proposal allocations, curricula, or supplemental checks, and are promoted only if they pass independent holdout evaluations with positive net gain, zero regression on protected tasks, and bounded resource ratios (Appendix~\ref{app:meta-evolution}). We specify L1/L2 as development protocols and evaluate runtime stage execution and bounded near-success restart in the experiments below.

\section{Experiments}\label{sec:experiments}
We evaluate SCAR across three complementary regimes: (1) large-scale simulation benchmarks with trace-guided refinement and bounded restart, (2) real-world visual-feedback execution on a dual-arm robot, and (3) offline trajectory synthesis from a single teleoperated demonstration.

\subsection{Evaluation Setup}
In RoboDojo-Sim~\cite{robodojo} (part of the XPolicyLab ecosystem~\cite{xpolicylab}), executable code policies serve as the physical action executor backed by registered skills, perception modules, and recovery routines. The benchmark spans 54 task configurations across five capability dimensions—\emph{Generalization}, \emph{Precision}, \emph{Long-Horizon}, \emph{Memory}, and \emph{Open}—testing spatial variation, contact-rich manipulation, multi-step sequencing, state tracking, and open-ended instructions.

We evaluate 6,300 initial episodes across three random seeds (seeds 0, 1, and 2) and report both benchmark Score (points) and Success Rate (SR, \%). Dimension-level metrics are episode-weighted within each seed, and macro averages weight all five dimensions and three seeds equally. Public baseline scores reflect the official RoboDojo leaderboard snapshot from October 17, 2026~\cite{leaderboard}. Selected near-success failures receive at most one trace-guided restart from the initial state (Appendix~\ref{app:evaluation}). The native task checker evaluates final completion independently of the runtime's stage receipts.

\subsection{Benchmark Performance}
As shown in Table~\ref{tab:leaderboard}, SCAR achieves a macro SR of 36.12\% (42.14 Score) after restart, exceeding the reported values for $\pi_{0.5}$ (6.93\%), VPP2 (32.26\%), and GPT-6-Astra (22.48\%). Notably, SCAR attains the \textbf{highest Precision SR (35.83\%)} among all compared leaderboard entries and reaches \textbf{56.00\% SR on Memory} tasks. These results demonstrate the ability of executable code policies to perform contact-sensitive assembly and state-dependent manipulation. Table~\ref{tab:leaderboard} compares system-level outcomes under each method's development procedure.

While WorldScape-R$^2$SI (39.35\%) and EmbodiedEvo (38.95\%) achieve higher macro SR, SCAR exhibits a pronounced gap on Generalization (21.67\% SR vs.\ 30.50\% for GPT-6-Astra), motivating the fine-grained layout and task diagnostics in Section~\ref{sec:task-analysis}.

\subsection{Failure Restart}
% BEGIN GENERATED TABLE: restart_ablation
\begin{table}[t]
\centering
\caption{Failure-restart results. Macro SR follows Table~\ref{tab:leaderboard}; successes are summed over configurations.}
\label{tab:restart}
\small
\begin{tabular*}{\columnwidth}{@{\extracolsep{\fill}}lrr@{}}
\toprule
Evaluation & Successes & Macro SR (\%) \\
\midrule
Before restart & 2,018 & 34.37 \\
After restart & 2,129 & 36.12 \\
\bottomrule
\end{tabular*}
\end{table}
% END GENERATED TABLE: restart_ablation

Targeted skill and prompt refinement followed by a single bounded restart increases total successful episodes from 2,018 to 2,129 (+111 episodes), lifting macro SR from 34.37\% to 36.12\% (Table~\ref{tab:restart}). As illustrated in Fig.~\ref{fig:recovery}, positive gains appear consistently across all five dimensions and all three seeds, led by Generalization (+2.00 percentage points) and Memory (+1.89 pp), with Open gaining +1.25 pp. These improvements concentrate in a subset of task configurations.

Each selected case is retried from its initial task state after revising the implicated skills and execution prompt. Successful initial cases and unselected failures retain their original outcomes. The two rows therefore compare initial execution with the combined refinement-and-retry procedure. Within-attempt continuation instead retains the current scene and verified progress while using the remaining physical budget.

\subsection{Physical Code-Policy Execution}\label{sec:real-world}
To validate real-world execution, we deploy the code-policy generator on a dual-arm Cobot Magic robot equipped with front and dual-wrist Orbbec cameras (Fig.~\ref{fig:real-cobot-demo}). The task requires sequential two-drawer rearrangement: opening the first drawer, storing an orange block inside, closing it, then opening the second drawer, retrieving a blue block onto the tabletop, and closing the drawer. During execution, GPT-6 Astra continuously synthesizes manipulation code from live multi-view visual feedback without human intervention (Appendix~\ref{app:real-world}). Typed receipts, the episode ledger, and explicit recovery modules are not enabled in this physical configuration.

As reported in Table~\ref{tab:real-world}, the initial policy succeeds in 0/10 trials. After incorporating human input during pre-evaluation refinement, the refined policy completes the full multi-step sequence in \textbf{8/10 unassisted physical trials}. Both versions are evaluated over ten trials, and the recording shows one of the refined version's eight successes. The generated code invokes manipulation interfaces; the figure's pseudocode summarizes their operation order, with each \texttt{pick\_place} spanning grasping, transport, and release.

\begin{table}[t]
\centering\small
\caption{Cobot Magic results over 10 unassisted trials per version. Human input occurs only during pre-evaluation refinement.}
\label{tab:real-world}
\setlength{\tabcolsep}{3pt}
\begin{tabular*}{\columnwidth}{@{\extracolsep{\fill}}lrr@{}}
\toprule
Evaluation & Successes / trials & SR (\%) \\
\midrule
Before refinement & 0 / 10 & 0 \\
After refinement & 8 / 10 & 80 \\
\bottomrule
\end{tabular*}
\end{table}

\subsection{Qualitative Execution Examples}
Recorded multi-view rollouts connect the execution contracts to the physical dependencies encountered during manipulation.

In desktop organization (Appendix Fig.~\ref{fig:complex-workspace}), the robot places the clock, figurine, and mouse before moving the keyboard with both arms. Completed placements identify task progress, whereas current gripper ownership determines whether both arms are available for the transfer. Knowing that an object reached its target therefore does not establish that its gripper can be reused. Digit arrangement repeats the same placement capability, but each call must bind a different object and account for the target occupancy left by earlier placements. The ledger supplies this changing object and progress context.

Shirt folding introduces a geometric dependency: folding the first sleeve changes the garment contour used to select the second sleeve's grasp, and both folds change the geometry for the final two-handed body fold. A grasp computed before these motions may no longer describe the current garment. Fresh-state observation lets each operation use the geometry produced by the preceding one.

Holder packing (Fig.~\ref{fig:contact-support}) requires one arm to stabilize the container while the other inserts four items sequentially. Support and insertion are grouped within one coordinated operation, with a verified nonterminal boundary after the items are seated and support is released. Declaring each insertion an independent verified stage would conflict with the continuing support requirement. This example shows why stage boundaries follow changes in physical dependencies, rather than every individual primitive call.

In threaded-part assembly, head views provide the global arrangement of the colored pairs, while wrist views expose local contact geometry for alignment. Together, the examples relate object identity, changing geometry, and persistent support to the conditions that code policies must preserve across operations.

\subsection{Task, Layout, and Seed Analysis}\label{sec:task-analysis}
Breaking down Generalization performance reveals a sharp 21.11-point gap between standard workspace layouts (32.22\% SR) and randomized layouts (11.11\% SR), with all restart gains occurring on standard arrangements. Adapting spatial grasp synthesis and placement heuristics to unstructured object poses therefore remains a key priority for code-policy generation.

At the task level (Appendix~\ref{app:task-results}), SCAR achieves high success rates on individual tasks across several dimensions—such as \texttt{press\_by\_number} (99.33\%), \texttt{pour\_liquid\_into\_cup} (96.00\% on standard layouts), \texttt{align\_blocks} (93.33\%), and \texttt{play\_tic\_tac\_toe} (88.67\%)—while contact-sensitive tasks like \texttt{fasten\_screws} (2.00\%) remain difficult.

Comparisons within each dimension reveal requirements hidden by the averages. Tube insertion and coin deposit outperform screw fastening in Precision; tic-tac-toe and kong preparation outperform holder packing and table organization in Long-Horizon. In Memory, covering blocks and pressing by number outperform block swapping and sequence imitation. In Open, block alignment and general pickup outperform some storage and conveyor tasks. These contrasts distinguish contact-sensitive execution, sustained coordination, and sequential-state tracking as separate targets for code-policy refinement.

Across all 54 configurations, restart improvements concentrate in 13 task variants; the remaining 41 retain their initial success totals. The added successes are 36, 37, and 38 on seeds 0, 1, and 2, respectively, with a post-restart macro SR population standard deviation of 0.30 pp.

\subsection{Code-Policy Trajectory Generation}\label{sec:trajectory-generation}
Beyond direct online control, SCAR's programmatic representation serves as a layout-conditioned trajectory generator. Starting from a single successful teleoperated demonstration, the agent parses task stages, object relations, and key waypoints, then synthesizes a layout-parameterized code policy. The agent constructs hypothetical scenes with randomized layouts and assesses potential collisions, action order, and trajectory continuity through its own spatial reasoning, depth estimation, and scene modeling. It uses these assessments to revise the generator without simulation or physical rollout feedback during generation. As a downstream use example, the generated trajectories are used in VLA training; Fig.~\ref{fig:trajectory-generation} shows the trained model's autonomous physical execution on a multi-object box-packing task (Appendix~\ref{app:trajectory-generation}).

\section{Conclusion}
We presented \textbf{SCAR}, a framework that grounds agent-designed manipulation code policies in physical stage readiness. By coupling a typed capability registry with boundary receipts, fresh-state admission checks, and a persistent episode ledger, SCAR ensures that multi-stage programs advance only when workspace preconditions have been verified and enables state-preserving replanning after recoverable interruptions. Across 6,300 initial RoboDojo-Sim episodes, trace-guided skill and prompt refinement with bounded restart boosts macro success to 36.12\% and achieves the highest Precision success rate (35.83\%) among the compared methods. Real-world trials on a Cobot Magic dual-arm robot confirm that visual-feedback code refinement lifts unassisted task success from 0/10 to 8/10, while single-demonstration trajectory synthesis provides training data for downstream VLA policies. Future work targets randomized layouts and torque-sensitive assembly.

{\small
\bibliographystyle{ieeenat_fullname}
\bibliography{references}
}

\appendix
% BEGIN SECTION: appendix
\makeappendixheader
% BEGIN SECTION: appendix_architecture
\section{Architecture and Capability Interfaces}
\label{app:architecture}

\paragraph{Appendix organization.}
Appendix~\ref{app:architecture} introduces the architecture and capability interfaces; Appendix~\ref{app:algorithm-specification} specifies execution and selection; Appendix~\ref{app:contracts} details execution contracts, boundary predicates, and composition examples; and Appendix~\ref{app:recovery} describes recovery. Appendices~\ref{app:capability-evolution} and~\ref{app:meta-evolution} detail capability development and mechanism evolution, with the equations summarized in the main text. Appendix~\ref{app:evaluation} gives the RoboDojo evaluation protocol; Appendix~\ref{app:task-results} reports task-, layout-, and seed-level results; Appendix~\ref{app:reproducibility} covers reproducibility and additional analysis; Appendix~\ref{app:real-world} describes the real-world platform and evaluation; Appendix~\ref{app:trajectory-generation} explains demonstration-to-code trajectory generation; and Appendix~\ref{app:supplementary-videos} presents supplementary multi-camera frames.

Figures~\ref{fig:overview} and~\ref{fig:recursive} distinguish runtime handoffs from development and inheritance. The capability registry assigns stable identities to executable programs, skills, reusable memory, and their versioned dependencies. These identities connect runtime execution with the capability revisions selected during development.

System~1 executes physical actions and validates motor outputs. System~2 selects a task-compatible worker, composes adaptive plans, and proposes capability revisions. System~3 compares improvement mechanisms through their descendants. Before the first action, the outer router binds a task-compatible code-policy worker; an adaptive code-policy worker then executes stage compositions within the selected episode. The registry and frozen source snapshots maintain capability identities across these responsibilities.

At generation $g$, the capability state is $\C_g=(\mathcal P_g,\mathcal S_g,\mathcal K_g,\mathcal D_g)$, comprising executable Code policies, registered skills, reusable structured memory, and versioned source and dependency descriptors. The improvement mechanism is represented separately by $\M_g$. Each capability is $(\iota,v,e,I_c,O_c,\phi_c,\beta_c)$: a handle, version, executor, input and output types, state predicates, and binding and resource metadata. An operation defines behavior; a skill exposes an invocation; a strategy organizes calls; a stage verifies a subgoal; and a recovery restores an execution condition. For task $q$, $o_t=\Omega(s_t)$ denotes the observation and $h_t$ records identities, ownership, protected progress, checkpoints, and action history. The external benchmark checker evaluates simulator state after execution, separately from policy observations and stage receipts.

The composition objective selects a task plan under the current contracts, ownership state, and resource budget:
\begin{equation}\label{eq:conceptualopt}
\begin{aligned}
\pi_t^*&\in\arg\max_{\pi\in\Pi(\C_g)}\mathbb E[U(q,s_{\mathrm{end}})\mid o_t,h_t,\pi],\\[-1pt]
\text{s.t. }&\operatorname{Contracts}(\pi,\R_t)=1,\\
&\operatorname{Ownership}(\pi,h_t)=1,\quad\operatorname{Cost}(\pi)\preceq B_t.
\end{aligned}
\end{equation}
The execution interface specifies schema-constrained proposals, deterministic admission, segment watchdogs, and physical-action debiting. Executing capability $c$ induces $(s_{t+1},h_{t+1},z_t)=\mathsf F_c(s_t,h_t)$, where $z_t$ records completion, blockage, or recovery.
% END SECTION: appendix_architecture
% BEGIN SECTION: appendix_algorithm_specification
\section{Execution and Selection Specification}
\label{app:algorithm-specification}
This section specifies execution transitions and development-selection predicates for Algorithm~\ref{alg:dsr}; Algorithm~\ref{alg:dsr-detailed} details the procedure.

\paragraph{Episode state and fixed profile.}
The episode state comprises the ledger $h$, receipt bank $\R$, consumed identifier set $U$, plan tail $T$, observed output-contract types $K$, blocked count $f$, consultation count $k$, executed-segment count $n$, elapsed consultation time $a$, and strategy mode $m$. Initially, $\R,U,T,K$ are empty, $f=k=n=a=0$, and $m$ is unset. The robot, scene, ownership, protected progress, completed actions, and resource use persist across consultations. The profile in Table~\ref{tab:runtime_limits} permits eight consultations, 16 executed segments, 600 physical steps per adaptive segment, 180 seconds per consultation, and 600 aggregate consultation seconds. Guards are checked before a new consultation; an accepted tail continues under its segment and physical limits. A consultation times out after $\min(180,600-a)$ seconds. Every attempted consultation increments $k$ and adds elapsed time to $a$, including rejection and timeout; $a>600$ terminates immediately. Each popped step increments $n$, and recovery and verification share the task's physical-step budget.

\paragraph{\textsc{PlanOK}.}
\textsc{PlanOK} requires a decision to satisfy the registered schema and capability/executor bindings. Execute decisions contain one to eight steps, and stop decisions contain zero steps. An accepted plan satisfies $n+|\mathrm{steps}|\le16$, terminal-last ordering, and distinct identifiers outside $U$. Empty-input capabilities require empty context; other contexts name an existing verified receipt or an earlier plan step with a matching output contract. The first accepted decision may be direct or adaptive. Direct execution contains one terminal whole policy, which has an empty input contract and is admitted at the initial boundary before any segment or protected work; direct stop has no steps. Later accepted decisions are adaptive. Accepted identifiers enter $U$ permanently, including canceled tail steps. Invalid and timed-out decisions consume consultation resources without consuming identifiers or segments. Ownership, preconditions, and the exact predecessor receipt and payload are checked again immediately before execution.

\paragraph{Completion, blockage, and \textsc{Fatal}.}
After a controller runs, its stage postcondition determines whether the receipt is stored under the step identifier. The receipt binds the contract, capability and version, scene sequence, physical cost, and private continuation payload. A newly observed output-contract type enters $K$ and resets $f$; a repeated type, recovery, or whole-policy completion leaves $f$ unchanged. Recovery and whole policies issue no typed stage receipt, and a terminal stage stores its receipt before exit. Physical actions are debited throughout precondition checking, execution, and postcondition verification. The adaptive watchdog interrupts a segment at 600 physical steps; direct execution has no segment watchdog. A recoverable precondition, receipt, controller, postcondition, or watchdog failure cancels queued and unacknowledged commands and the unexecuted tail, retains the scene and recorded state, and increments $f$; $f\ge3$ terminates. Direct-mode failure terminates. \textsc{Fatal} covers global physical-step or command-budget exhaustion, episode-identity changes, observation freshness violations, invalid action fields or orientations, gripper/observation or consultation-port contract violations, and global strategy-resource exhaustion. Consultation and segment guards are checked before a new consultation, while an accepted tail may continue. Aggregate consultation time above 600 seconds terminates immediately. Native success is evaluated externally after execution.

\paragraph{Development reservation and selection.}
For selected cases $\widehat D$, development reserves $|\widehat D|(1+B^{\rm dev}_{\rm proposals})$ physical trials: one for the frozen parent and the remainder for the full proposal cap. Every sibling uses the same parent, baseline feedback, selected cases, and registered checks, and is materialized as an isolated package with fixed strategy/proposal model parameters and public interfaces. The incumbent $C^*$ begins at the parent. A sibling replaces it only when checked successes strictly increase and every parent and incumbent native and checked success is preserved case by case. The returned flag identifies a changed selected descendant, while episode, proposal, and wall-time costs are recorded.

\paragraph{\textsc{Accept}.}
Let $J=\mathcal T_g$, $D_j=D_{g,j}$, and $H_j=H_{g,j}$. The holdout covers at least two task scopes, with at least three cases and two seeds per scope, and is disjoint from development by physical case identity. Parent and candidate mechanisms receive the same frozen per-task capability, pool, and resource caps, and each selects its own curriculum and allocation. Their descendants and the original capabilities are independently evaluated on the same holdouts using the fixed native checker and outer checks; original evaluation is outside matched development caps. For $b\in\{p,c,0\}$, let $u^b_{j,x}$ denote native success, $z^b_{j,x}$ native success combined with all outer checks, $\bar z^b_j=|H_j|^{-1}\sum_{x\in H_j}z^b_{j,x}$, and $G=|J|^{-1}\sum_j(\bar z^c_j-\bar z^p_j)$. \textsc{Accept} requires $G\ge\tau_G>0$, $\bar z^c_j\ge\bar z^p_j$ for every task, preservation of parent and original native and checked successes on each paired case, $F_c\le\tau_F$ from Eq.~\textup{(\ref{eq:meta-selection-error})}, and $cost^c_k\le\tau_k cost^p_k$ for aggregated development episodes, proposals, and wall seconds. Acceptance also requires completed branches.

\paragraph{Evidence and inheritance.}
Every independent evaluation binds its task, full case hash, descendant hash, and evaluator identity. Verification checks completed trials and the content-hash closure of frozen inputs, mechanisms, capabilities, cases, observations, development caps, thresholds, evaluator, descendants, receipts, outcomes, and native traces. The lineage verifier rechecks this closure before atomically committing candidate descendants and their generating mechanism against the expected parent. Otherwise, the existing capability--mechanism pair is retained. Completed, ledger-bound development evidence, including rejected trials, is released for later proposals; holdout, original-protection, and future-holdout outcomes remain sealed.

\begin{algorithm*}[p]
\caption{Detailed SCAR execution, capability revision, and mechanism inheritance}
\label{alg:dsr-detailed}
\fontsize{8.5}{9.7}\selectfont
\begin{algorithmic}[1]
\Require Development case $q$, step budget $B_{\mathrm{ep}}$, committed $(\C_g,\M_g)$, original $\C_0$, ledger $\E_g$, checker $N$, fixed checks $\mathcal Q^{\mathrm{out}}$, caps $B^{\mathrm{dev}}$, thresholds $\tau$, tasks $J=\mathcal T_g$, pools $D_j=D_{g,j}$, holdouts $H_j=H_{g,j}$. Holdouts: $\geq2$ tasks, $\geq3$ cases/$\geq2$ seeds per task; physical cases disjoint from development.
\Ensure Episode record and committed pair $(\C_{g+1},\M_{g+1})$
\Function{Episode}{$q,\C_g,B_{\mathrm{ep}}$}
  \State Bind exact-task code-policy worker; initialize $h,\R,U,T,K\gets\emptyset$; blocked count $f$, calls $k$, segments $n$, call time $a\gets0$; mode $m\gets\bot$
  \State \textbf{if} the code-policy worker has no strategy \textbf{then} run once under $B_{\mathrm{ep}}$; \textbf{return} $(trace,\R,cost,N(trace))$ after independent scoring; \textbf{end if}
    \While{physical steps $<B_{\mathrm{ep}}$}
      \If{$T=\emptyset$}
        \State \textbf{if} $k\ge8$ or $a\ge600$ s or $n\ge16$ \textbf{then break while-loop}; \textbf{end if}
        \State Acquire fresh RGB/proprioception; \textbf{if} \textsc{Fatal} \textbf{then break while-loop}; \textbf{end if}
        \State $k\gets k+1$; query strategy agent (Eq.~\textup{(\ref{eq:agent})}) with timeout $\min(180\text{ s},600\text{ s}-a)$; add every call's elapsed time to $a$, including rejection/timeout
        \State \textbf{if} $a>600$ s \textbf{then break while-loop}; \textbf{end if}
        \State Check schema/registry, distinct IDs outside $U$, receipt order, terminal-last, $n+|steps|\le16$; execute: $1$--$8$ steps; stop: $0$
        \State Require later accepted decisions adaptive; a direct execute decision has one terminal whole policy; a direct stop has no steps; whole policies require initial state and empty input
        \State \textbf{if} rejected/timeout \textbf{then} record feedback; consume no IDs/segments; \textbf{continue while-loop}; \textbf{end if}; \quad \textbf{if} valid stop \textbf{then break while-loop}; \textbf{end if}
        \State $m\gets strategy$; $T\gets steps$; permanently add all accepted IDs to $U$, including IDs of subsequently canceled steps
      \EndIf
      \State Pop $s$ from $T$; $n\gets n+1$; record the segment's starting physical-step count and resolve its exact episode receipt/payload
      \State Check fresh precondition/ownership, run controller, then verify postcondition; at every action boundary enforce/debit $B_{\mathrm{ep}}$ and, for adaptive mode, interrupt at 600 segment steps; abort this sequence on error
      \If{precondition, receipt, controller, postcondition, or watchdog fails}
        \State Cancel queued/unacknowledged commands and all of $T$; preserve scene, $h,\R,U$, executed actions, and costs
        \State \textbf{if} \textsc{Fatal} or $m=$direct \textbf{then break while-loop}; \textbf{end if}
        \State $f\gets f+1$; \textbf{if} $f\ge3$ \textbf{then break while-loop}; \textbf{end if}
      \Else
        \State \textbf{if} verified stage \textbf{then} store receipt (Eq.~\textup{(\ref{eq:receipt})}) under $s$'s ID; if its type $\notin K$, add that type to $K$ and set $f\gets0$; \textbf{end if}
        \State Recovery/whole policies issue no typed receipt and do not reset $f$; \textbf{if} terminal \textbf{then break while-loop} after receipt storage; \textbf{end if}
      \EndIf
    \EndWhile
  \State Cancel pending commands/tail; return $(trace,\R,cost,u)$, where $u\gets N(trace)$ is evaluated after execution, outside the agent
\EndFunction
\Function{Develop}{$C,M,D,B^{\mathrm{dev}}$}
  \State From $D$ only, $M$ selects cases $\widehat D$, registered checks, and proposal allocation; reserve $|\widehat D|(1+B^{\mathrm{dev}}_{\mathrm{proposals}})$ physical trials before execution; enforce all caps throughout
  \State Evaluate frozen $C$ once; initialize $C^*\gets C$; every sibling uses this same parent and baseline feedback
  \For{each allocated proposal}
    \State Materialize an isolated executable sibling with fixed strategy/proposal models and interfaces; evaluate on the same $\widehat D$ and checks
    \State Replace $C^*$ iff total checked successes strictly increase and all parent/incumbent native/checked successes are preserved per case
  \EndFor
  \State Return frozen $C^*$, changed-descendant flag $d$, realized costs, and hash-complete development receipts
\EndFunction
\State $(trace,\R,cost,u)\gets\Call{Episode}{q,\C_g,B_{\mathrm{ep}}}$; add completed development evidence to $\E_g$
\State Propose registered-field change $\widetilde\M_g\ne\M_g$ from completed development evidence; freeze $N,\mathcal Q^{\mathrm{out}},\{H_j\}_j,\tau$; seal holdouts from proposer/\textsc{Develop}; set $\M_g^p\gets\M_g$, $\M_g^c\gets\widetilde\M_g$
\ForAll{$b\in\{p,c\}$ and task scopes $j\in J$}
  \State $(\C^b_{g+1,j},d_j^b,cost_j^b,\E_j^b)\gets\Call{Develop}{\C_{g,j},\M_g^b,D_j,B^{\mathrm{dev}}}$; both branches start from the same frozen inputs and caps
  \State Evaluate descendants independently on the same $H_j$ with $N,\mathcal Q^{\mathrm{out}}$; bind receipts to task, case/descendant hashes, and evaluator identity
\EndFor
\State Evaluate each original $\C_{0,j}$ on $H_j$ with $N,\mathcal Q^{\mathrm{out}}$ outside the development caps; define $z^b_{j,x}=u^b_{j,x}\land\bigwedge_{r\in\mathcal Q^{\mathrm{out}}}v^b_{j,x,r}$ for $b\in\{p,c,0\}$
\State $G\gets|J|^{-1}\sum_j(\bar z^c_j-\bar z^p_j)$, where $\bar z^b_j=|H_j|^{-1}\sum_xz^b_{j,x}$; compute $F_c$ by Eq.~\textup{(\ref{eq:meta-selection-error})}; $cost^b_k\gets\sum_j cost^b_{j,k}$
\State $A\gets(G\ge\tau_G>0)\land(\forall j:\bar z^c_j\ge\bar z^p_j)\land\bigwedge_{j,x}\{u^c_{j,x}\ge u^p_{j,x},z^c_{j,x}\ge z^p_{j,x},u^c_{j,x}\ge u^0_{j,x},z^c_{j,x}\ge z^0_{j,x}\}$
\State $A\gets A\land(F_c\le\tau_F)\land\bigwedge_{k\in\{episodes,proposals,\mathrm{wall\ time}\}}(cost^c_k\le\tau_k cost^p_k)$; require every trial and matching hashes for frozen inputs, policies, descendants, evaluator, cases, receipts, native traces, observations, and outcomes
\State \textbf{if} $A$ and lineage re-verification succeeds \textbf{then} atomically commit $(\{\C^c_{g+1,j}\}_j,\widetilde\M_g)$ against the expected parent; \textbf{else} retain exactly $(\C_g,\M_g)$; \textbf{end if}
\State Release completed, ledger-bound development receipts, including rejected trials; seal all holdout and original-protection outcomes
\end{algorithmic}
\end{algorithm*}
% END SECTION: appendix_algorithm_specification

% BEGIN SECTION: appendix_contracts
\section{Structured Execution Contracts}
\label{app:contracts}
\paragraph{Decision schema.}
The execution-strategy protocol defines four top-level fields: \texttt{strategy}, \texttt{action}, \texttt{rationale}, and \texttt{steps}. Strategy selects direct or adaptive mode, and action selects execute or stop. The rationale is a nonempty string of at most 1,500 characters. A plan contains at most eight steps, each specifying \texttt{id}, \texttt{capability}, \texttt{executor}, and \texttt{context}. An identifier starts with a letter and contains at most 64 letters, digits, underscores, or hyphens; the schema rejects additional properties.

The following plan specifies a toast composition:
\begin{quote}\small\ttfamily
strategy: adaptive; action: execute\\
steps:\\
\quad id: insert01; capability: insert\_slices\\
\quad executor: verified\_stage; context: empty\\
\quad id: lever02; capability: finish\_lever\\
\quad executor: verified\_stage; context: insert01
\end{quote}
The insertion stage emits \texttt{toast.inserted/v1}, the input type required by the lever stage. Validation checks the predecessor dependency, and execution resolves the numerical payload from the verified receipt.

The \texttt{whole\_policy} executor is terminal, has an empty input contract, and is admitted at the initial boundary before any segment or protected progress. Direct mode selects one whole policy. A \texttt{verified\_stage} issues its typed receipt after postcondition verification, whereas a nonterminal \texttt{recovery} returns primitive completion to the supervisor. Adaptive mode composes verified stages and recoveries. Registered handoffs also include \texttt{eggs.seated/v1} for lid finishing and \texttt{laptop.headset\_placed/v1} for laptop storage.

\paragraph{Validation and lineage.}
Plan validation checks registration, executor identity, remaining segment allowance, input types, fresh step identifiers, whole-policy initial-state conditions, and terminal ordering. At execution, ownership and preconditions are checked again. Identifiers from an accepted plan remain consumed even if its tail is canceled. Each receipt records contract type, capability and revision identity, observation sequence, physical steps, and a private result value. Agent requests omit the private value; the trace and receipt references retain episode and stage lineage.

\paragraph{Observation and action boundaries.}
The worker receives the head camera and available wrist cameras as 480$\times$640 unsigned 8-bit RGB/RGBA observations, together with camera calibration, instruction, and whitelisted measured robot state. The state includes arm and gripper joints and end-effector poses, with optional TCP and delta poses. Admission validates numeric shapes, finite values, rigid transforms, and unit quaternions. Evaluator, debug, and ground-truth fields remain outside the observation interface. Each action uses a fresh indexed observation, and the output specifies both arms' end-effector poses and scalar gripper commands in $[0,1]$.

\paragraph{Boundary verification.}
A nonterminal handoff requires empty known and uncertain ownership. Both grippers open, and three fresh observations check the stage predicate and protected positions. A protected-object displacement above 6\,mm blocks the handoff, and measured grippers must meet the 0.95 open threshold. Required remaining physical reserves are 230 steps for eggs, 180 for toast, and 330 for laptop; protected objects subsequently use an 8\,mm tolerance. Terminal verification uses fresh observations and checks empty ownership and open grippers after the task-specific continuation. The independent native checker supplies final benchmark success.

\begin{table}[t]
\centering\small
\caption{Frozen adaptive execution limits. Consultations count inner strategy calls; the outer first-action router is separately recorded.}
\label{tab:runtime_limits}
\begin{tabular}{lr}\toprule
Resource & Limit\\\midrule
Submitted steps per plan & 8\\
Strategy consultations per episode & 8\\
Executed segments per episode & 16\\
Blocked segments without new receipt type & 3\\
Physical steps per adaptive segment & 600\\
Individual consultation time (s) & 180\\
Aggregate consultation time (s) & 600\\\bottomrule
\end{tabular}
\end{table}

\paragraph{Transitions and interruption.}
The supervisor executes the accepted plan tail until completion or a recoverable interruption. On blockage, it clears queued motor work, unacknowledged commands, pending target waits, and unexecuted steps. The same robot and scene remain active, and measured gripper and end-effector states are refreshed before watchdog handling, including when a grip executed before acknowledgement. Rejected decisions return validation feedback. A new verified output-contract type resets the blocked count; view recovery leaves it unchanged. Global physical-budget exhaustion, observation freshness errors, episode changes, malformed actions, and global strategy-budget errors terminate execution. A stop decision has an empty tail, and an environment reset creates a separately counted physical attempt.
\subsection{Task Decomposition and Code-Policy Compositions}\label{app:composition-examples}
The following compositions express each task as an ordered set of operation roles. A role is instantiated through an eligible code-policy or skill binding with task-specific objects, destinations, and contracts. Multiple operations can be grouped inside one executable stage when they require continuous contact or coordinated motion.

\paragraph{Toast preparation.}
The structured plan above combines \texttt{insert\_slices} $\rightarrow$ \texttt{finish\_lever}. The first stage establishes \texttt{toast.inserted/v1}; the lever stage consumes its compatible receipt and checks the current state before execution.

\paragraph{Egg placement and lid closing.}
The task can be organized as \emph{seat the eggs} $\rightarrow$ \emph{finish the lid}. The registered \texttt{eggs.seated/v1} handoff connects the seated-egg state to the lid-finishing stage.

\paragraph{Laptop and headset storage.}
A composition uses \emph{place headset} $\rightarrow$ \emph{store laptop}. The registered \texttt{laptop.headset\_placed/v1} handoff carries the verified intermediate state into the laptop-storage stage.

\paragraph{Desktop organization.}
The agent can combine \emph{arrange clock and figurine} $\rightarrow$ \emph{place mouse on mat} $\rightarrow$ \emph{move keyboard with both arms}. These operations combine object-placement roles with a bimanual transport role; the ledger retains completed placements when the keyboard operation begins.

\begin{figure*}[t]
\centering\includegraphics[width=\textwidth]{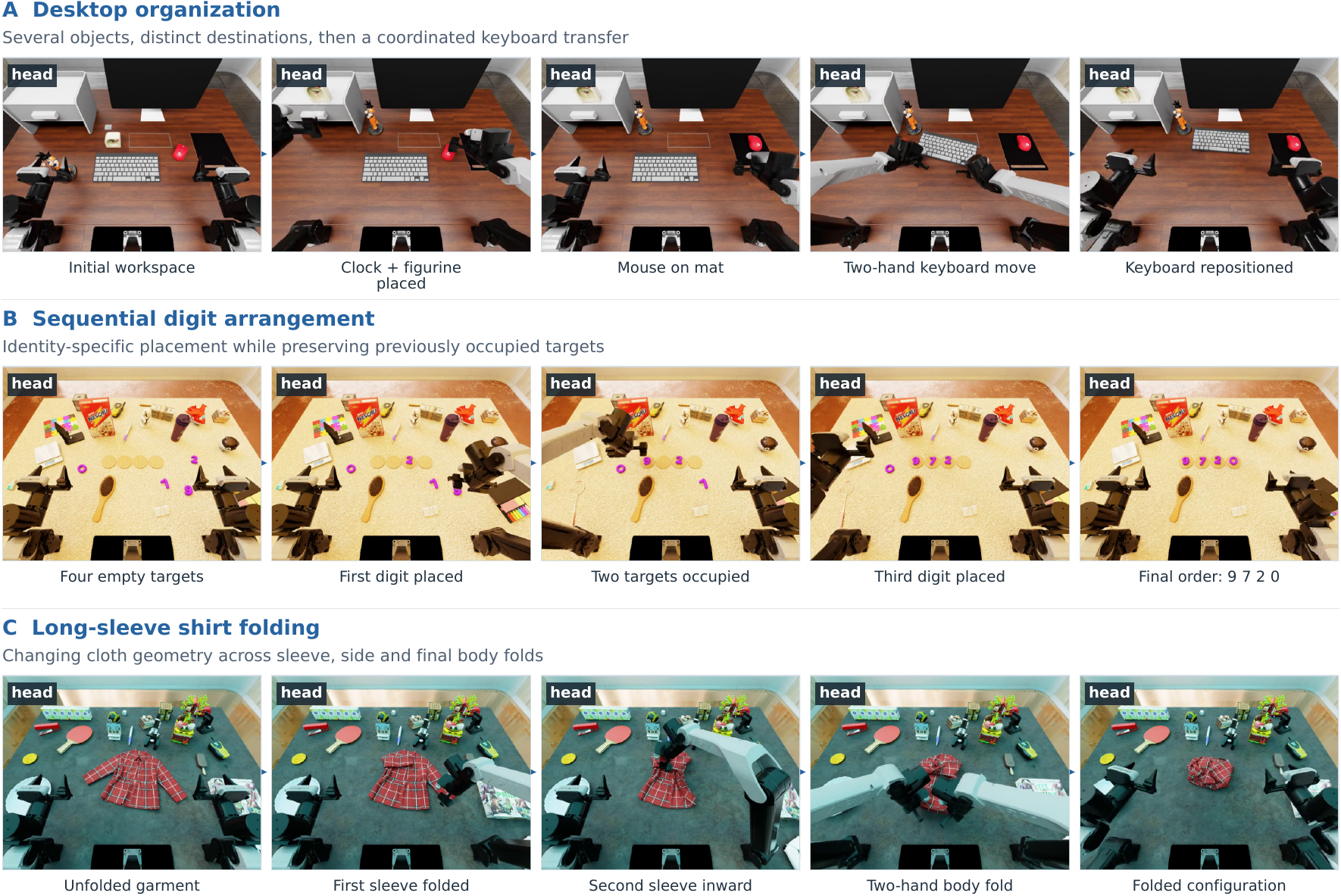}
\caption{\textbf{Multi-stage manipulation across workspaces.} Chronological head-camera frames show desktop organization, digit placement, and shirt folding, including bimanual transport and changing cloth geometry.}
\label{fig:complex-workspace}
\end{figure*}

\paragraph{Digit arrangement.}
The agent repeats \emph{identify digit and target} $\rightarrow$ \emph{place selected digit} for the remaining targets. The target mapping in Fig.~\ref{fig:complex-workspace} yields the final left-to-right order $9,7,2,0$. Object identity and occupied targets provide the context for subsequent placements.

\paragraph{Shirt folding.}
A composition uses \emph{fold first sleeve} $\rightarrow$ \emph{fold second sleeve} $\rightarrow$ \emph{two-handed body fold}. Each operation uses the garment geometry produced by earlier motions and the current observation.

\paragraph{Mug hanging.}
The task combines \emph{identify mug and peg} $\rightarrow$ \emph{grasp mug} $\rightarrow$ \emph{move and release at peg}. The same operation roles can be parameterized by the selected mug and peg as the scene changes.

\paragraph{Holder packing.}
The composition uses \emph{support holder} $\rightarrow$ \emph{insert items in sequence} $\rightarrow$ \emph{release holder}. When one arm must maintain support, the support and insertion motions are grouped within the coordinated operation. A nonterminal verified handoff is admitted after ownership is cleared and the grippers are open.

\paragraph{Threaded-part manipulation.}
For each red, purple, or yellow pair, the agent combines \emph{select pair} $\rightarrow$ \emph{align parts} $\rightarrow$ \emph{join parts}. Object identity and the current scene guide selection; the corresponding code policy handles local contact geometry.

At a verified nonterminal boundary, the executor checks the postcondition, ownership, open grippers, and fresh observations before issuing a typed receipt. When a recoverable blockage interrupts a composition, queued work and the unexecuted tail are canceled; if episode limits permit, the next decision uses the retained scene, receipt bank, progress, and remaining budget. A verified stage can instead continue the accepted plan tail.
% END SECTION: appendix_contracts
% BEGIN SECTION: appendix_recovery
\section{Stateful Recovery}
\label{app:recovery}
\paragraph{Ownership and placement.}
The ledger records verified attachments separately from hypotheses and retains uncertain ownership until measurements resolve it. A placement checkpoint contains the object identity, destination position and quaternion, placement tolerance, support identity and quaternion, support feature path and position, and scene sequence. One unresolved placement occupies the checkpoint at a time. Resumption uses a fresh observation and resolved attachment ownership; support drift must remain within 6\,mm in position and $8^\circ$ in orientation.

When the measured gripper remains closed, the observed object pose is compared with the end-effector and stored attachment transform. Position must satisfy the registered grasp tolerance, and orientation must be within $15^\circ$. When the gripper is already open, stable release is observed before ownership is retired. A placement with no remaining attachment still requires an empty closed-arm state and stable placement. Successful recovery clears the checkpoint and records primitive completion; subsequent stage verification issues the typed receipt.

\paragraph{View and contact recovery.}
\texttt{clear\_view} refreshes the observation and may move open arms with empty ownership. \texttt{withdraw\_contact} applies to recorded lid-closing or latch-pressing stages with closed arms and empty object ownership, moving each involved arm upward by 8\,cm before opening. \texttt{inspect\_state} refreshes observations while retaining the current interpretation and progress. These operations use the recorded contact and grasp state to prepare the next task action.

\paragraph{Independent part evidence.}
Toast and laptop register an \texttt{independent\_parts} profile that separately segments object bodies and selected parts while retaining the tracker and physical ledger. An accepted part has confidence of at least 0.3, at least 30 supporting pixels, at least 80\% of its pixels inside the independently measured parent, and a bounding box within the parent. Its area is below 65\% of a headset or stand parent, or 40\% of a toaster parent. Cross-category body masks with intersection-over-union of at least 0.70 are rejected as shared identities; surviving hypotheses pass the original instance-overlap and competition gates.

The headset bridge combines independent headband and ear-cushion evidence. Two distinct cushion centers define the transverse axis, and a visible far-arc headband patch supplies the contact location. Cushion separation is 4--30\,cm; the bridge patch contains at least 30 points within bounded spatial support. Hinge and insertion-floor features use their task-specific geometric acceptance criteria.

% END SECTION: appendix_recovery
% BEGIN SECTION: appendix_development
\section{Capability-Development Protocol}
\label{app:capability-evolution}

\subsection{Executable objects and proposal boundaries}

The L1 protocol develops capabilities represented by a program registry, executable skill bindings, structured memory, and a frozen dependency closure. The proposal interface registers three targets: \texttt{code\_policy}, \texttt{skill}, and \texttt{memory}. A task-to-operation mapping selects the implementation to revise. Code and skill proposals materialize a changed registered implementation and rebind the operation and its public skill alias; both use the same source-materialization path. Memory proposals update JSON memory while preserving source bytes.

Before proposal generation, the adapter verifies the parent's frozen bundle, native descriptor, source hash, and registered class. It uses the \texttt{frozen-program-service} transport with explicit descriptor and asset paths. The request contains current source and structured memory, the registered class, allowed method contract, development feedback, and capability assessment. This text-based source-development interface is distinct from the runtime strategy agent's visual observation interface.

A source proposal returns \texttt{source}, \texttt{memory}, and \texttt{rationale}. Admission parses the abstract syntax tree and preserves imported capabilities, registered class bases, and public method signatures, including constructor arguments and decorators. Dynamic code-evaluation primitives are rejected. Code and skill candidates change the executable syntax tree after docstrings are removed. Static admission verifies interface compatibility, followed by execution-based assessment of the candidate.

Materialization creates an isolated package snapshot containing the changed implementation and unified patch. It updates the descriptor's source hash and implementation revision, pins dependencies, and changes the selected operation and corresponding skill binding while preserving other registry entries. The frozen child bundle retains the strategy/proposal model configuration and the code-policy execution backend. Default limits are 1~MiB for source context, 64~MiB for the package, 4,096 files, and 128 records for the action/stage trace projection. These proposal limits are separate from the episode's physical-action budget.

\subsection{Evidence projection and failure localization}

Source proposals use completed development receipts bound to the task, case, descendant, and verifier. Feedback projection retains public outcomes and bounded action/stage evidence, removes arbitrary private fields and paths, and verifies the evidence closure. When a stage diagnostic exists, the earliest supported discrepancy is retained with its source identity and observation age, independently of surrounding trace truncation. References to future events are rejected, and native outcomes remain linked to their execution receipts.

Capability assessment records the available inventory, observed symptom, source identity, hypothesis, native outcome, and required-check outcomes. Infrastructure-only histories produce infrastructure diagnostics; capability and mechanism proposals use non-infrastructure receipts. Native outcomes and check status remain separate fields. Strategy/proposal model parameters, sensor and action contracts, benchmark checkers, outer acceptance thresholds, and holdout access form fixed boundaries. The resulting development evidence links observed symptoms to hypotheses for subsequent proposals.

\subsection{Development selection}

The native improver receives positive episode, proposal, and wall-time caps. For $n$ selected cases and $N$ proposals, it reserves $n(1+N)$ trials to evaluate the parent and all candidates. The parent is evaluated first in the isolated workspace, and each candidate branches from that same parent and baseline feedback.

For each candidate, a complete receipt records the native-success Boolean $u_x$ and the requested Boolean checks $v_{x,r}$ over the check set $\mathcal Q$. Checked success is their conjunction:
\begin{equation}\label{eq:checked-success}
 z_x(\C;\mathcal Q)=u_x(\C)\prod_{r\in\mathcal Q}v_{x,r}(\C).
\end{equation}
Mandatory and meta-policy-selected supplemental checks remain fixed across sibling trials. A candidate replaces the incumbent when it strictly increases the checked-success count and preserves all baseline and incumbent native and checked successes. Ties retain the incumbent, making selection reproducible from the paired case records.

The selected object is either a candidate or the retained parent. Its report records the development decision and trial evidence. Independent outer evaluation and lineage admission govern inheritance. Each native-improver invocation develops one task, while the planning API determines task priorities.

\subsection{Online source-development route}

An online source-development route proposes package-level edits from recorded failure reports. It verifies allowed files and executable syntax, freezes the candidate package, compares parent and child with an agent-provided regression, and runs an independent frozen software suite. Admission requires the regression to fail for the parent and pass for the child, while the independent suite passes. The resulting \texttt{ADMITTED\_FOR\_NEXT\_DEVELOPMENT\_LAYOUT} status authorizes an isolated next-layout development attempt; independent evaluation and lineage selection govern later promotion.

\section{Mechanism-Evolution and Inheritance Protocol}
\label{app:meta-evolution}\label{sec:l2}\label{sec:inheritance}

Figure~\ref{fig:recursive} summarizes the matched development branches and joint inheritance. This section gives the mechanism schema, holdout conditions, and lineage requirements.

\subsection{Admissible mechanism space}

Table~\ref{tab:meta-schema} specifies the L2 meta-policy. Every field is required, and unknown fields are rejected. Each weight is finite and lies in $[0,100]$, with positive total mass within each weight family. This space allows the mechanism to change priorities and development choices while retaining the fixed outer evaluation contract:
\begin{equation}\label{eq:meta-policy}
\M_g=(w^{\mathrm{fail}},w^{\mathrm{prop}},\kappa,n_D,n_S,\mathcal Q^+).
\end{equation}

\begin{table}[t]
\centering
\small
\setlength{\tabcolsep}{3pt}
\begin{tabular}{@{}p{0.40\columnwidth}p{0.52\columnwidth}@{}}
\toprule
Field & Default and admissible meaning\\
\midrule
\texttt{failure\_weights} & Six weights, each 1: perception, planning, control, verification, memory, unknown\\
\texttt{proposal\_weights} & Code:Skill:Memory $=3{:}2{:}1$\\
\texttt{curriculum} & \texttt{failure\_first} or \texttt{coverage\_first}\\
\shortstack[l]{\texttt{development\_}\\\texttt{cases\_per\_task}} & Default 3; integer 3--64\\
\texttt{minimum\_seeds} & Default 2; integer 2--16, at most cases per task\\
\shortstack[l]{\texttt{supplemental\_}\\\texttt{checks}} & Default empty; registered check names per task\\
\bottomrule
\end{tabular}
\caption{L2 meta-policy schema in the development protocol. The benchmark checker, held-out cases, strategy/proposal model parameters, and outer acceptance profile are fixed outside this schema.}
\label{tab:meta-schema}
\end{table}

For proposal budget $N$ and type weights $w_k$, allocation assigns $a_k=\lfloor Nw_k/\sum_\ell w_\ell\rfloor$ proposals to type $k$, then distributes the remainder by descending fractional part with lexical tie breaking. Proposal budgets range from 1 to 128. Failure priority sums the weights of failed non-infrastructure development records for each task. Failure-first curriculum orders cases by recorded failure-domain weight and case identity; coverage-first orders them by seed and case identity. Both meet the minimum distinct-seed requirement before filling the requested number of cases.

Supplemental checks extend the mandatory development checks using registered catalogue names. The RoboDojo adapter registers \texttt{native\_task\_success} and \texttt{physical\_actions}, and the controller's internal stability guard is retained as control evidence.

\subsection{Mechanism proposal and matched branches}

The meta-proposer receives the parent policy, projected development records, and the registered check catalogue. It returns a changed policy, a bounded testable hypothesis, and unique evidence identifiers from the supplied non-infrastructure records. The schema fixes the policy fields and evaluator code. Each comparison covers at least two independent problems spanning two tasks, with a pinned initial bundle and public development cases for each problem.

Parent and candidate mechanisms receive equal episode, proposal, and wall-time caps, and each branch records its actual usage. Separate workspaces produce frozen descendants, selection flags, costs, and supporting evidence. The initial capability is rehashed before and after each branch. Both mechanisms share the starting state, candidate pool, and caps, while their selected curricula can differ as part of the intervention.

The native adapter identifies each physical attempt by task, seed, layout index, and layout-file hash, and launches an independent attempt for each case. A comparison using an identical settled simulator state records a state-restoration receipt together with the case identity.

\subsection{Holdout and protection constraints}

Holdouts are disjoint from discovery and development by physical case identity. The identity hash excludes bookkeeping labels such as split and failure hypothesis, while native admission includes the layout-file hash and rejects overlap with released development memory. Each generation preregisters a fresh cohort containing at least three cases and two seeds per task. Seed values may occur in both development and holdout, while physical cases remain disjoint; outer cohort size and task coverage are fixed.

The verifier evaluates each descendant using the same fixed case and outer-check request; the meta-policy remains within the development branch. Each receipt binds the task, full case digest, descendant digest, verifier identity, and native evidence files. The outer selector reconstructs checked-success means and cost totals from receipts and campaign records and checks completeness, uniqueness, and integrity. This task-macro gain is distinct from benchmark Score.

Acceptance requires positive gain, preservation of each task's checked performance, and preservation of parent-branch native and checked successes on paired cases. The candidate is judged by the selection-error fraction of Eq.~\textup{(\ref{eq:meta-selection-error})}. For task scope $j$ let $d_j^c$ indicate a changed selected candidate descendant; over the holdout $H_{g,j}$ of task $j$,
\begin{equation}\label{eq:meta-selection-error}
F_c=\frac{\sum_j\sum_{x\in H_{g,j}}d_j^c[1-z_x(\C^c_{g+1,j})]}{\max(1,\sum_j|H_{g,j}|d_j^c)}.
\end{equation}
The parent branch's corresponding fraction is used to check the selection error attributed to the intervention. For branch $b$, let $d_j^b$ indicate a changed selected descendant for task scope $j$; the corresponding development-selection error fraction is
\begin{equation}
 F^b=\frac{\sum_j\sum_{x\in H_{g,j}}d_j^b(1-z_x^b)}
 {\max(1,\sum_j|H_{g,j}|d_j^b)}.
\end{equation}
This fraction counts failed holdout outcomes following positive development selection. The candidate must also satisfy its fixed fraction cap and the per-resource cost-ratio limits.

Original-capability protection evaluates $\mathcal C_{0,j}$ once on each holdout case and preserves every original native and checked success across generations. These baseline trials belong to outer verification and are outside the matched development caps. The protected cases form an explicit finite set.

\subsection{Atomic lineage and experience release}

The outer harness freezes the parent and candidate meta-policies, records admission and evaluation receipts, and invokes a fixed selector. Before commit, the lineage store verifies the comparison, recomputes selection, checks the expected parent, and confirms that the strategy/proposal model configuration is unchanged. An accepted child creates a content-addressed history record and advances the current pointer atomically; retaining the parent preserves its existing state. The history supports reconstruction and rollback from recorded evidence.

To reconstruct the next generation, the system verifies the committed meta-decision, locates the task-specific candidate campaigns, and checks inherited descendant dependencies against the committed evidence. The capability library and its generating meta-policy are inherited together, and the lineage pointer advances through an accepted commit.

A completed immutable campaign ledger authorizes release of development-trial receipts from both branches. Holdout, outer-validation, and original-protection records, including future holdouts for the campaign, remain sealed. Released attempts are deduplicated by physical-case identity, descendant identity, and evidence hashes. On read, public records are rederived from copied requests and receipts. Rejected branches can contribute development evidence, while inherited executable bytes come from accepted descendants.
% END SECTION: appendix_development
% BEGIN SECTION: appendix_evaluation
\section{RoboDojo Evaluation Protocol}
\label{app:evaluation}

\subsection{Task inventory and layout weighting}
The recorded code-policy evaluation summary contains 162 configuration--seed rows for seeds 0, 1, and 2. Its 54 configurations cover Generalization, Precision, Long-Horizon, Memory, and Open capabilities. Generalization includes standard and random-layout variants of the same base tasks. Table~\ref{tab:task-results} reports all configuration-level results.

For every configuration and seed, the summary records episode counts, initial and final success rates, and initial and final Score. Metrics are aggregated within each dimension and seed using the source task definitions, then averaged equally across seeds and dimensions. Table~\ref{tab:leaderboard} reports the dimension and macro values, and the task table retains the configuration records:
\begin{equation}
\overline m=\frac{1}{3}\sum_{s=0}^{2}\frac{1}{5}\sum_{d=1}^{5}m_{d,s},
\label{eq:benchmark-macro}
\end{equation}
where $m_{d,s}$ is the episode-weighted metric for dimension $d$ and seed $s$.

The public entries in Table~\ref{tab:leaderboard} use the official leaderboard snapshot available on 17 October 2026 and retrieved on 20 October. Their order follows recorded paper submissions, model releases, or dated announcements, with same-day entries retaining announcement order. These comparison entries and the SCAR summary use their respective recorded sources.

\begin{figure*}[t]
\centering
\includegraphics[width=\textwidth]{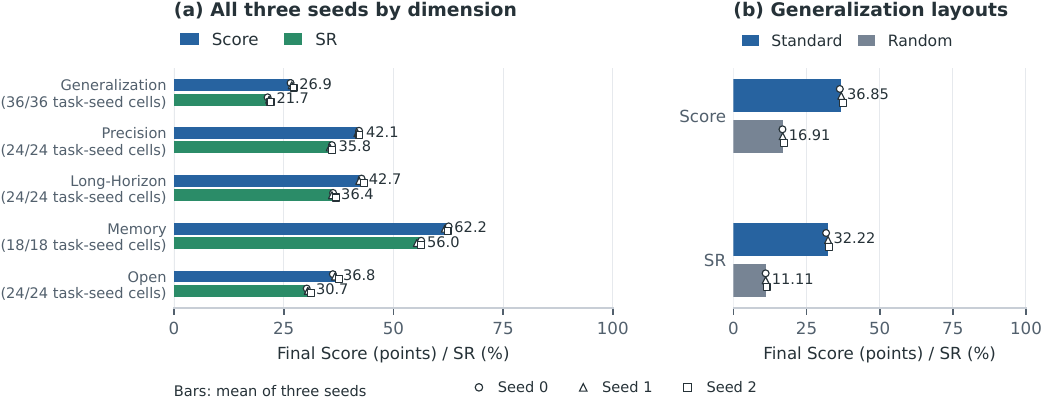}
\caption{Three-seed final evaluation summary. Score and success rate are aggregated by dimension; markers show seed-level values. Generalization separates standard and random-layout configurations. The plotted aggregates follow Equation~\ref{eq:benchmark-macro}.}
\label{fig:three-seed-diagnostics}
\end{figure*}

\subsection{Metric sources and aggregation}
Table~\ref{tab:restart} reports the total successful episodes summed from the configuration-level results across all three seeds: 2,018 before restart and 2,129 after restart, an increase of 111. The dimension, task, and seed diagnostics summarize the recorded configuration-level results.

Benchmark SR uses the five-dimension aggregation in Eq.~\eqref{eq:benchmark-macro}, consistent with Table~\ref{tab:leaderboard}. SCAR Score values use the recorded Score fields, with episode weighting within each dimension and equal dimension weighting in the macro average. Five final Score fields exceed 100 and are retained as recorded in Table~\ref{tab:score-anomalies}.

\begin{table}[t]
\centering\small
\caption{Raw final Score fields above 100 in the supplied summary.}
\label{tab:score-anomalies}
\begin{tabular}{@{}lrr@{}}
\toprule
Configuration & Seed & Raw Score \\
\midrule
\texttt{align\_blocks} & 0 & 101.9 \\
\texttt{press\_by\_number} & 0 & 107.0 \\
\texttt{press\_by\_number} & 1 & 105.9 \\
\texttt{align\_blocks} & 2 & 101.9 \\
\texttt{press\_by\_number} & 2 & 106.7 \\
\bottomrule
\end{tabular}
\end{table}

% END SECTION: appendix_evaluation
% BEGIN SECTION: appendix_task_results
\section{Per-Task Quantitative Results}
\label{app:task-results}
Table~\ref{tab:task-results} reports all 54 configurations aggregated over seeds 0, 1, and 2. Standard and random Generalization layouts are retained as separate rows to make task and layout variation visible.
% BEGIN GENERATED TABLE: task_results
\begin{table*}[p]
\centering
\caption{Recorded summaries for all 54 runnable configurations, aggregated over seeds 0, 1, and 2. Dimension-level Score appears in Table~\ref{tab:leaderboard}; Appendix~\ref{app:evaluation} explains the distinction between these detailed records and run-level totals. The suffix \texttt{\_random} identifies a random-layout variant of the same Generalization base task.}
\label{tab:task-results}
\fontsize{8}{9.4}\selectfont
\setlength{\tabcolsep}{3pt}
\begin{tabular}{@{}llrrrrrr@{}}
\toprule
Configuration & Dim. & $N$ & Initial successes & Final successes & Initial SR & Final SR & $\Delta$SR \\
\midrule
\texttt{arrange\_largest\_number} & Gen. & 75 & 27 & 27 & 36.00 & 36.00 & +0.00 \\
\texttt{arrange\_largest\_number\_random} & Gen. & 75 & 12 & 12 & 16.00 & 16.00 & +0.00 \\
\texttt{fold\_clothes} & Gen. & 75 & 33 & 42 & 44.00 & 56.00 & +12.00 \\
\texttt{fold\_clothes\_random} & Gen. & 75 & 6 & 6 & 8.00 & 8.00 & +0.00 \\
\texttt{hang\_mugs} & Gen. & 75 & 0 & 0 & 0.00 & 0.00 & +0.00 \\
\texttt{hang\_mugs\_random} & Gen. & 75 & 0 & 0 & 0.00 & 0.00 & +0.00 \\
\texttt{make\_toast} & Gen. & 75 & 3 & 3 & 4.00 & 4.00 & +0.00 \\
\texttt{make\_toast\_random} & Gen. & 75 & 0 & 0 & 0.00 & 0.00 & +0.00 \\
\texttt{pack\_objects\_into\_box} & Gen. & 75 & 6 & 6 & 8.00 & 8.00 & +0.00 \\
\texttt{pack\_objects\_into\_box\_random} & Gen. & 75 & 1 & 1 & 1.33 & 1.33 & +0.00 \\
\texttt{pour\_liquid\_into\_cup} & Gen. & 75 & 63 & 72 & 84.00 & 96.00 & +12.00 \\
\texttt{pour\_liquid\_into\_cup\_random} & Gen. & 75 & 51 & 51 & 68.00 & 68.00 & +0.00 \\
\texttt{push\_T} & Gen. & 75 & 36 & 45 & 48.00 & 60.00 & +12.00 \\
\texttt{push\_T\_random} & Gen. & 75 & 3 & 3 & 4.00 & 4.00 & +0.00 \\
\texttt{sort\_nesting\_dolls\_by\_size} & Gen. & 75 & 15 & 15 & 20.00 & 20.00 & +0.00 \\
\texttt{sort\_nesting\_dolls\_by\_size\_random} & Gen. & 75 & 21 & 21 & 28.00 & 28.00 & +0.00 \\
\texttt{stack\_blocks} & Gen. & 75 & 27 & 36 & 36.00 & 48.00 & +12.00 \\
\texttt{stack\_blocks\_random} & Gen. & 75 & 0 & 0 & 0.00 & 0.00 & +0.00 \\
\texttt{stack\_bowls} & Gen. & 75 & 36 & 36 & 48.00 & 48.00 & +0.00 \\
\texttt{stack\_bowls\_random} & Gen. & 75 & 3 & 3 & 4.00 & 4.00 & +0.00 \\
\texttt{store\_laptop\_and\_headphones} & Gen. & 75 & 5 & 5 & 6.67 & 6.67 & +0.00 \\
\texttt{store\_laptop\_and\_headphones\_random} & Gen. & 75 & 3 & 3 & 4.00 & 4.00 & +0.00 \\
\texttt{sweep\_blocks} & Gen. & 75 & 3 & 3 & 4.00 & 4.00 & +0.00 \\
\texttt{sweep\_blocks\_random} & Gen. & 75 & 0 & 0 & 0.00 & 0.00 & +0.00 \\
\texttt{build\_tower} & Prec. & 150 & 62 & 70 & 41.33 & 46.67 & +5.33 \\
\texttt{deposit\_coin} & Prec. & 150 & 88 & 94 & 58.67 & 62.67 & +4.00 \\
\texttt{fasten\_screws} & Prec. & 150 & 3 & 3 & 2.00 & 2.00 & +0.00 \\
\texttt{insert\_key} & Prec. & 150 & 36 & 44 & 24.00 & 29.33 & +5.33 \\
\texttt{insert\_tubes} & Prec. & 150 & 108 & 108 & 72.00 & 72.00 & +0.00 \\
\texttt{play\_Xylophone} & Prec. & 150 & 3 & 3 & 2.00 & 2.00 & +0.00 \\
\texttt{plug\_in\_charger} & Prec. & 150 & 41 & 41 & 27.33 & 27.33 & +0.00 \\
\texttt{pour\_balls\_into\_vase} & Prec. & 150 & 67 & 67 & 44.67 & 44.67 & +0.00 \\
\texttt{classify\_objects} & Long. & 150 & 71 & 71 & 47.33 & 47.33 & +0.00 \\
\texttt{fill\_egg\_holder} & Long. & 150 & 3 & 3 & 2.00 & 2.00 & +0.00 \\
\texttt{fill\_pen\_holder} & Long. & 150 & 5 & 5 & 3.33 & 3.33 & +0.00 \\
\texttt{make\_kong} & Long. & 150 & 99 & 111 & 66.00 & 74.00 & +8.00 \\
\texttt{organize\_table} & Long. & 150 & 4 & 13 & 2.67 & 8.67 & +6.00 \\
\texttt{play\_stacking\_toy} & Long. & 150 & 0 & 0 & 0.00 & 0.00 & +0.00 \\
\texttt{play\_tic\_tac\_toe} & Long. & 150 & 133 & 133 & 88.67 & 88.67 & +0.00 \\
\texttt{put\_bottles\_into\_dustbin} & Long. & 150 & 101 & 101 & 67.33 & 67.33 & +0.00 \\
\texttt{cover\_blocks} & Mem. & 150 & 137 & 137 & 91.33 & 91.33 & +0.00 \\
\texttt{imitate\_sorting\_sequence} & Mem. & 150 & 0 & 0 & 0.00 & 0.00 & +0.00 \\
\texttt{match\_and\_pick\_from\_conveyor} & Mem. & 150 & 94 & 94 & 62.67 & 62.67 & +0.00 \\
\texttt{press\_by\_number} & Mem. & 150 & 140 & 149 & 93.33 & 99.33 & +6.00 \\
\texttt{swap\_T} & Mem. & 150 & 116 & 124 & 77.33 & 82.67 & +5.33 \\
\texttt{swap\_blocks} & Mem. & 150 & 0 & 0 & 0.00 & 0.00 & +0.00 \\
\texttt{align\_blocks} & Open & 150 & 131 & 140 & 87.33 & 93.33 & +6.00 \\
\texttt{classify\_objects\_by\_language} & Open & 150 & 36 & 36 & 24.00 & 24.00 & +0.00 \\
\texttt{general\_pickup} & Open & 150 & 102 & 108 & 68.00 & 72.00 & +4.00 \\
\texttt{pick\_from\_conveyor\_by\_image} & Open & 150 & 1 & 1 & 0.67 & 0.67 & +0.00 \\
\texttt{pour\_by\_language} & Open & 150 & 5 & 5 & 3.33 & 3.33 & +0.00 \\
\texttt{solve\_equation} & Open & 150 & 69 & 69 & 46.00 & 46.00 & +0.00 \\
\texttt{stack\_blocks\_by\_language} & Open & 150 & 9 & 9 & 6.00 & 6.00 & +0.00 \\
\texttt{store\_tools\_in\_toolbox} & Open & 150 & 0 & 0 & 0.00 & 0.00 & +0.00 \\
\bottomrule
\end{tabular}
\end{table*}
% END GENERATED TABLE: task_results

\subsection{Three-seed dimension and layout diagnostics}
Figure~\ref{fig:three-seed-diagnostics} presents final Score and SR by dimension and seed, with separate standard and random Generalization layouts. The equal-dimension macro values are 42.14 Score and 36.12 SR.
% END SECTION: appendix_task_results
% BEGIN SECTION: appendix_reproducibility

\subsection{Task-level and seed analysis}
\begin{figure*}[t]
\centering\includegraphics[width=\textwidth]{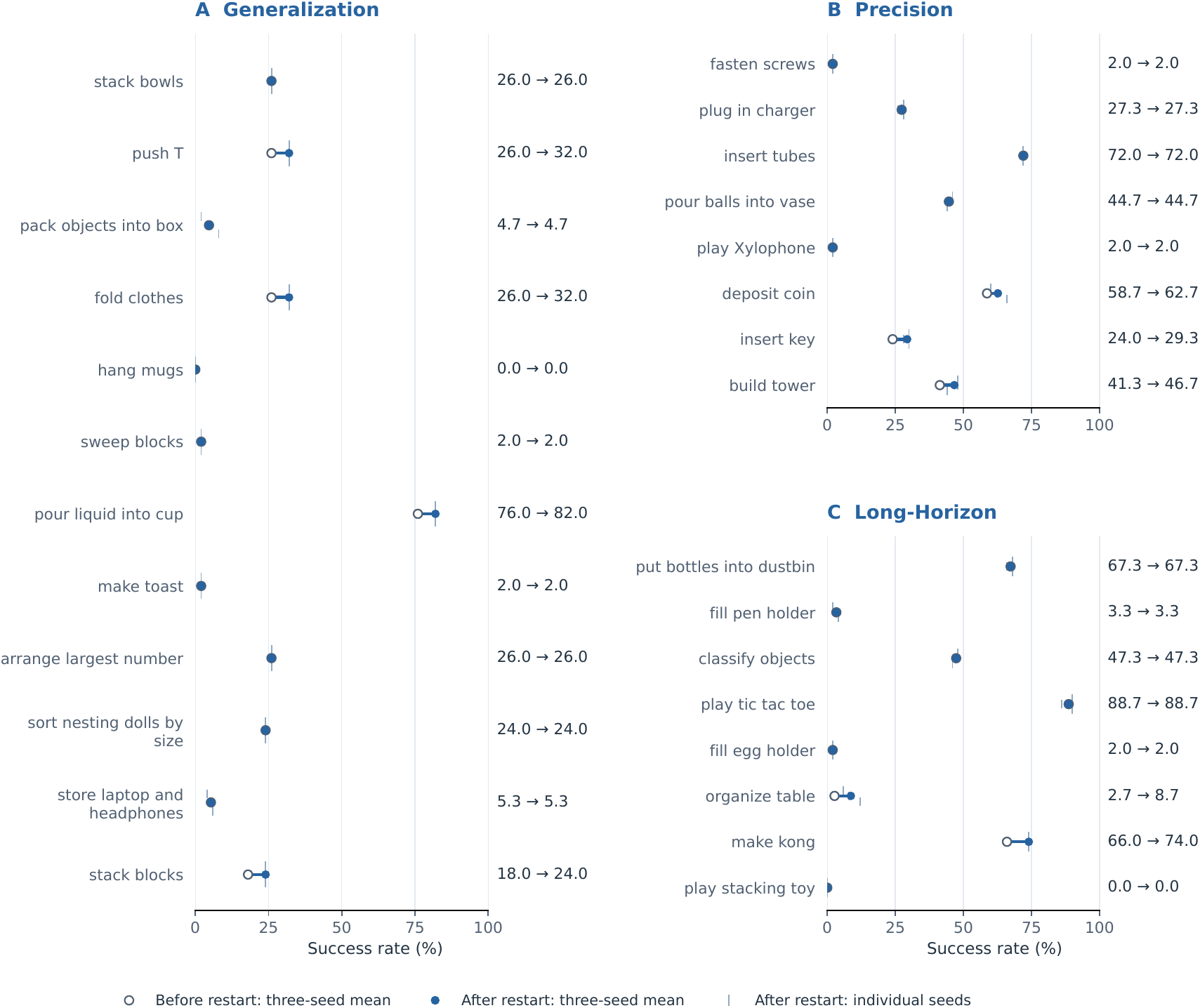}
\caption{\textbf{Per-task success rates across three seeds.} Generalization, Precision, and Long-Horizon use seeds 0, 1, and 2. Hollow and filled circles show the initial and final means; ticks show final values for each seed. Generalization combines the standard and random layouts for each base task.}
\label{fig:task-performance-main}
\end{figure*}
\begin{figure*}[t]
\centering\includegraphics[width=\textwidth]{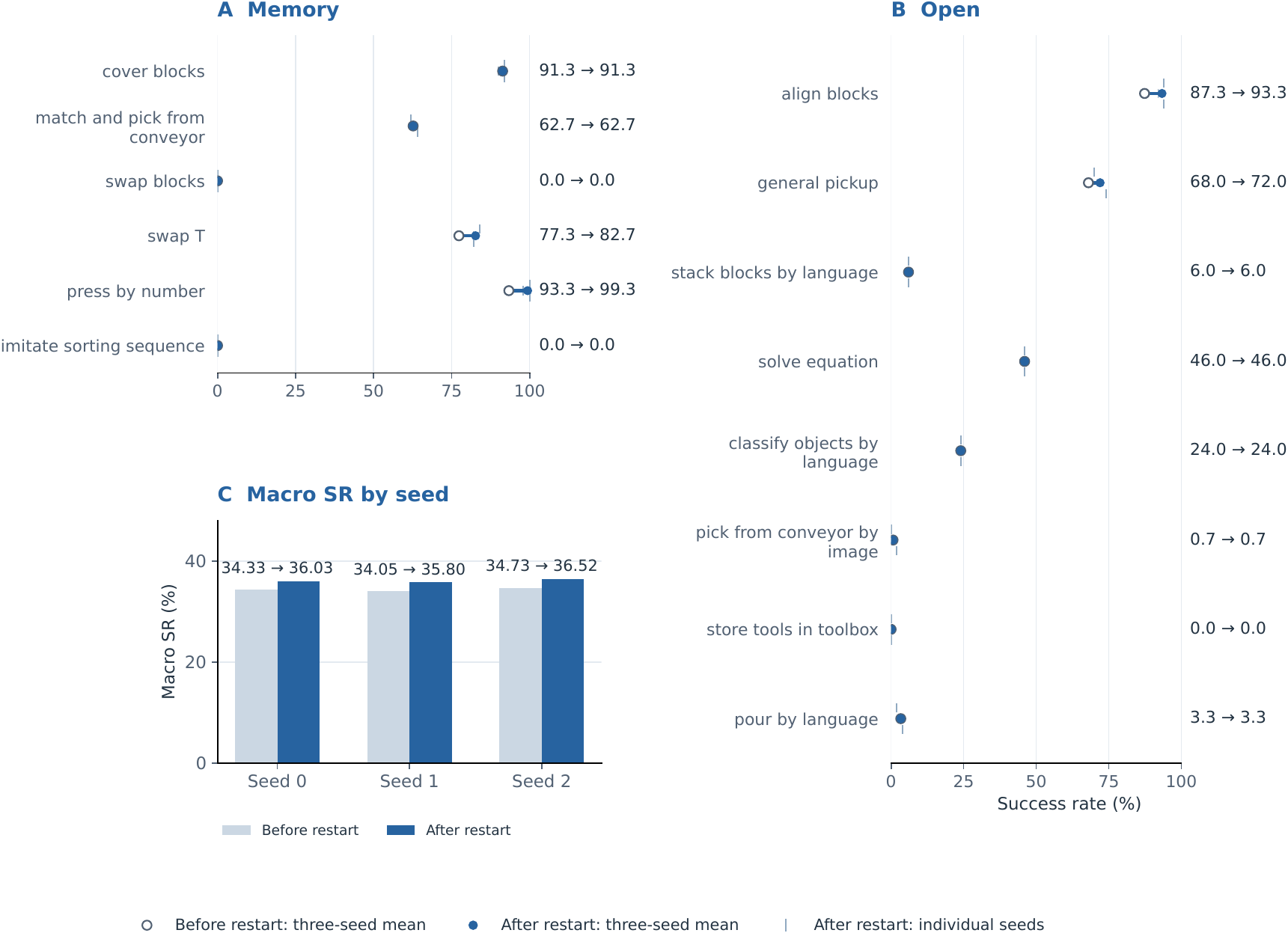}
\caption{\textbf{Memory, Open, and seed-level macro success rates.} Both dimensions use all three seeds; the lower-left panel shows before/after macro SR for each seed.}
\label{fig:task-performance-memory}
\end{figure*}
\paragraph{Task coverage.}
Figures~\ref{fig:task-performance-main} and~\ref{fig:task-performance-memory} cover all 42 base tasks. Thirteen of the 54 configurations record additional successful episodes after restart, distributed across all five dimensions. Section~\ref{sec:task-analysis} discusses Generalization using separate layout configurations and the other dimensions using task-level means.

\subsection{Variation across seeds}
Macro SR changes from 34.33\% to 36.03\% for seed 0, from 34.05\% to 35.80\% for seed 1, and from 34.73\% to 36.52\% for seed 2. The corresponding gains are 1.70, 1.75, and 1.78 percentage points. Final macro Scores are 42.05, 41.85, and 42.54. Across these seed-level macro values, the population standard deviations are 0.30 percentage points for final SR and 0.29 points for final Score. Figures~\ref{fig:task-performance-memory} and~\ref{fig:three-seed-diagnostics} show the seed, dimension, and layout breakdowns.

Every dimension records a positive SR change in each seed. Generalization adds 12 successes per seed, and Long-Horizon adds seven per seed. Precision adds seven, seven, and eight; Memory adds six, six, and five; and Open adds four, five, and six. The seed totals of 36, 37, and 38 sum to the 111-success change in Table~\ref{tab:restart}.

\section{Reproducibility and Additional Analysis}\label{app:reproducibility}
\paragraph{Quantitative input and provenance.}
The reported code-policy results use a \texttt{task\_accuracy.json} summary with recorded SHA-256:
\par\noindent\texttt{\small 8537c0d621bf5904b5f2803ede1d74f5}\\
\texttt{\small b183091630b2fbf11128e37331ebd283}\par
The recorded configuration rows supply the success totals and the task, dimension, seed, and benchmark macro metrics. The public entries in Table~\ref{tab:leaderboard} use the dated leaderboard snapshot identified in Appendix~\ref{app:evaluation}.

\paragraph{Artifact layout.}
The manuscript and reported numerical tables are in \texttt{main.tex}; \texttt{references.bib} contains the bibliography, and the \texttt{figure} directory contains the referenced figure files.

\paragraph{Rebuilding the paper.}
With a LaTeX distribution and BibTeX installed, compile the manuscript from the paper directory using:
\begin{lstlisting}
pdflatex -interaction=nonstopmode -halt-on-error main.tex
bibtex main
pdflatex -interaction=nonstopmode -halt-on-error main.tex
pdflatex -interaction=nonstopmode -halt-on-error main.tex
\end{lstlisting}
These passes resolve the bibliography and cross-references across the main text and appendices in the generated PDF.

\paragraph{Metric definitions.}
Success rate is reported as a percentage and Score in points. Within each seed, dimension metrics use episode weighting; the benchmark macro average weights the five dimensions equally. SR differences are reported in percentage points and Score differences in points, with differences computed before rounding.

\paragraph{Result coverage.}
The summary contains 162 configuration--seed rows across seeds 0, 1, and 2, representing 6,300 episodes. Table~\ref{tab:task-results} reports every configuration, Table~\ref{tab:restart} gives the aggregate restart comparison, and Fig.~\ref{fig:three-seed-diagnostics} presents dimension and seed variation.
The retained records provide configuration-level outcomes and multi-view execution examples. The reported restart contrast measures the combined procedure of targeted code-policy refinement and an additional attempt, using the same native task definitions and success checks for both conditions. L1/L2 specify development and selection protocols; the reported experiments evaluate execution and bounded restart.
% END SECTION: appendix_reproducibility
\clearpage
% BEGIN SECTION: appendix_videos
\onecolumn
\begingroup
\setlength{\intextsep}{3pt}
\section{Real-World Platform and Evaluation Protocol}\label{app:real-world}

\begin{figure}[t]
\centering\includegraphics[width=.38\textwidth]{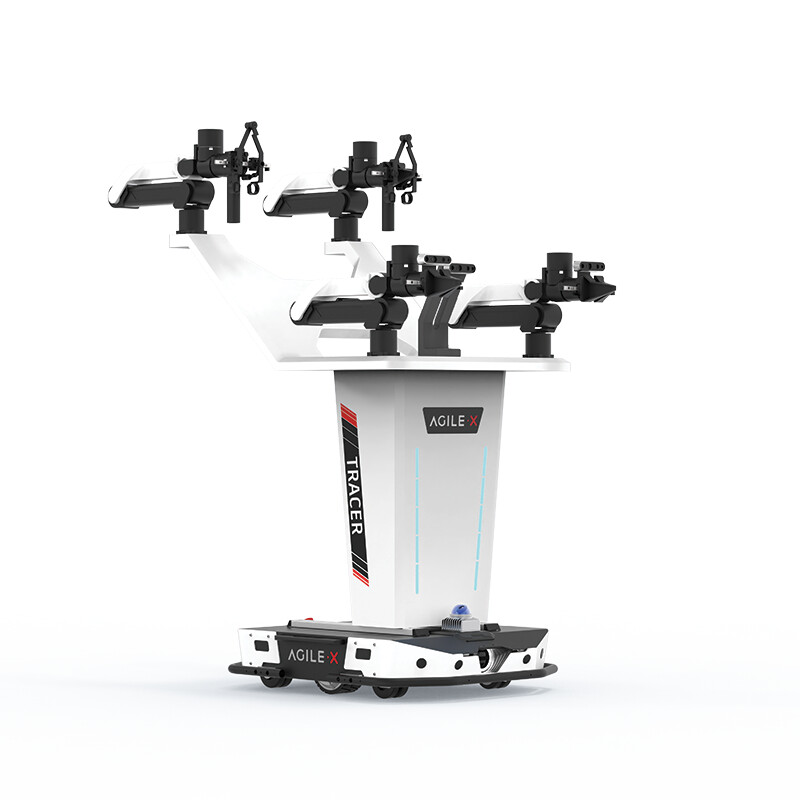}
\caption{\textbf{Cobot Magic platform reference.} Platform image supplied by the authors. The drawer task uses two robot arms and Orbbec cameras at the front and on both wrists; recorded task execution appears in Fig.~\ref{fig:real-cobot-demo}.}
\label{fig:cobot-platform}
\end{figure}

\subsection{Hardware and visual-feedback code execution}
The real-world experiment uses a Cobot Magic dual-arm platform (Fig.~\ref{fig:cobot-platform}; Table~\ref{tab:real-world-settings}). Orbbec cameras at the front and on the two wrists provide the visual observations used for scene reasoning. GPT-6 Astra generates executable code repeatedly as the task proceeds, using visual feedback to determine subsequent operations. No human takes over during the recorded demonstration. The pseudocode in Fig.~\ref{fig:real-cobot-demo} is a schematic summary of the operation sequence, rather than a transcript of the successive generated programs.

This configuration exercises the code-policy execution component. Typed receipts, the episode ledger, and explicit recovery modules are not enabled on the physical platform. Function calls in the figure denote manipulation operations within the visual-feedback loop, not verified-stage boundaries.

\subsection{Task initialization and completion}
The task starts with both drawers closed, an orange block on the tabletop, and a blue block in the second drawer. The required order is to open the first drawer, transfer the orange block into it, and close it, followed by opening the second drawer, transferring the blue block to the tabletop, and closing it. A pick-and-place operation includes grasping, transport, and release; the paired frames visualize these parts of one operation.

Completion requires the orange block to remain inside the first drawer, the blue block to rest on the tabletop, and both drawers to reach the setup's closed state after the prescribed sequence. The first drawer can retain a residual gap because of its hardware; its retracted state is treated as closed in this setup. This convention applies consistently to the recorded demonstration and the repeated-trial protocol. Unassisted completion additionally requires no human intervention during execution.

\subsection{Before-and-after evaluation}
Table~\ref{tab:real-world} compares the initial and refined versions on the two-drawer task, with 10 trials for each version. The initial version records 0 full-sequence successes, and the refined version records 8. Human input is provided during refinement before the evaluation trials. Both versions are evaluated without human operational help, corrections, or additional instructions during execution. Success rate is the number of successful full-sequence trials divided by 10. The recording in Fig.~\ref{fig:real-cobot-demo} is one of the eight successful trials of the refined version.

\begin{table}[ht]
\centering\small
\caption{Real-world code-generation and camera configuration.}
\label{tab:real-world-settings}
\begin{tabular}{@{}p{.42\textwidth}p{.48\textwidth}@{}}
\toprule
Setting & Value \\
\midrule
Code-generation model & GPT-6 Astra \\
Code-update mode & Repeated generation during execution from visual feedback \\
Camera placement and manufacturer & Front, left wrist, right wrist; Orbbec \\
\bottomrule
\end{tabular}
\end{table}

\FloatBarrier
\section{Demonstration-to-Code Trajectory Generation}\label{app:trajectory-generation}
The input is one successful teleoperated trajectory. The agent identifies its task stages, object relations, and key actions, then constructs multiple hypothetical scenes with randomized object layouts. It uses spatial reasoning, depth estimation, and scene modeling to reason about the geometry and actions needed in these scenes. The agent writes a code policy that takes object layout as input and generates candidate motion trajectories. It assesses potential collisions, key-action order, and continuity using its estimated scene geometry, then revises the code policy and regenerates trajectories. This iterative feedback comes from the agent's own reasoning about the constructed scenes; no simulation or physical rollout feedback is used during generation.

As a downstream use of the trajectory-generating code policy, the generated trajectories are used to train a VLA model. The accompanying video and Fig.~\ref{fig:trajectory-generation} show autonomous physical execution by this trained model. The observed sequence places a watermelon model in a box and then grasps and transfers a banana model. It is a qualitative example of downstream execution; no comparative VLA training result or success rate across layouts is reported.

\section{Supplementary Manipulation Frames}\label{app:supplementary-videos}
The supplementary frame sheets cover eight manipulation recordings. Sequences 1, 3, and 4 show all three camera views. For sequences already summarized in Figs.~\ref{fig:complex-workspace} and~\ref{fig:contact-support}, only the complementary left- and right-wrist rows are retained here.

\begin{figure}[H]
\centering\includegraphics[width=.62\textwidth]{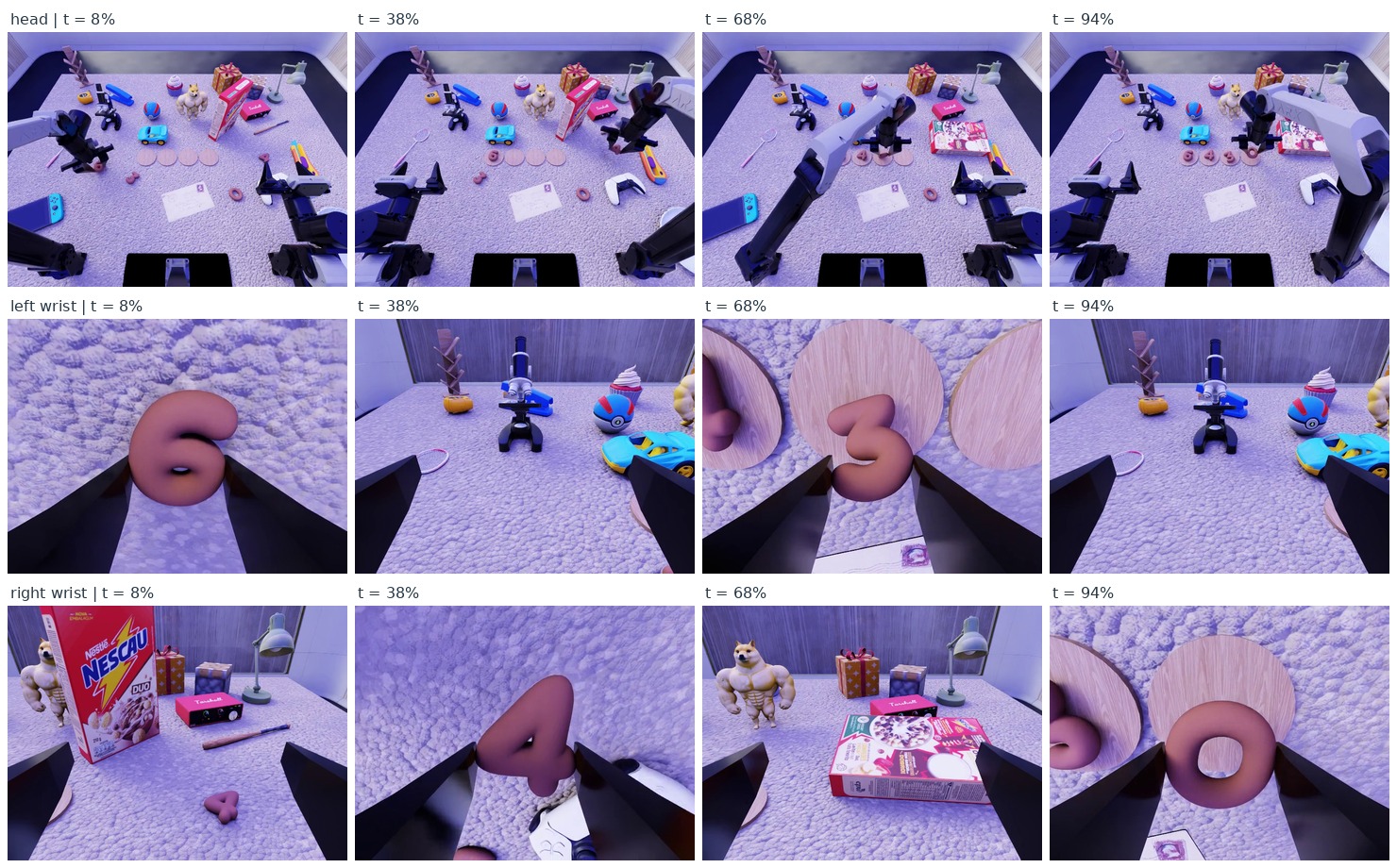}
\caption{\textbf{Sequence 1: object-rich tabletop scene.} Four time points across head, left-wrist, and right-wrist views.}
\label{fig:appendix-video-1}
\end{figure}
\begin{figure}[H]
\centering\includegraphics[width=.62\textwidth]{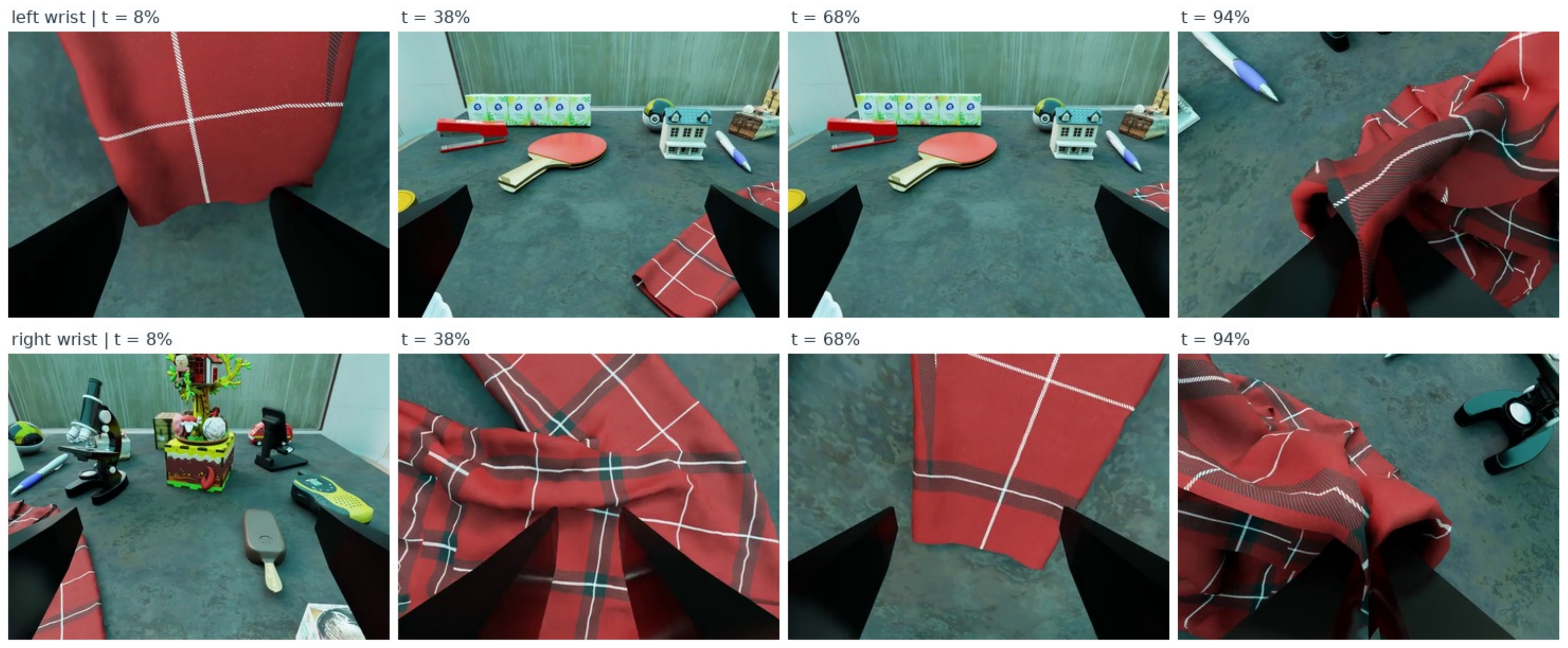}
\caption{\textbf{Sequence 2: shirt folding.} Wrist views complement the head-camera sequence in Fig.~\ref{fig:complex-workspace}.}
\label{fig:appendix-video-2}
\end{figure}
\clearpage
\begin{figure}[H]
\centering\includegraphics[width=.62\textwidth]{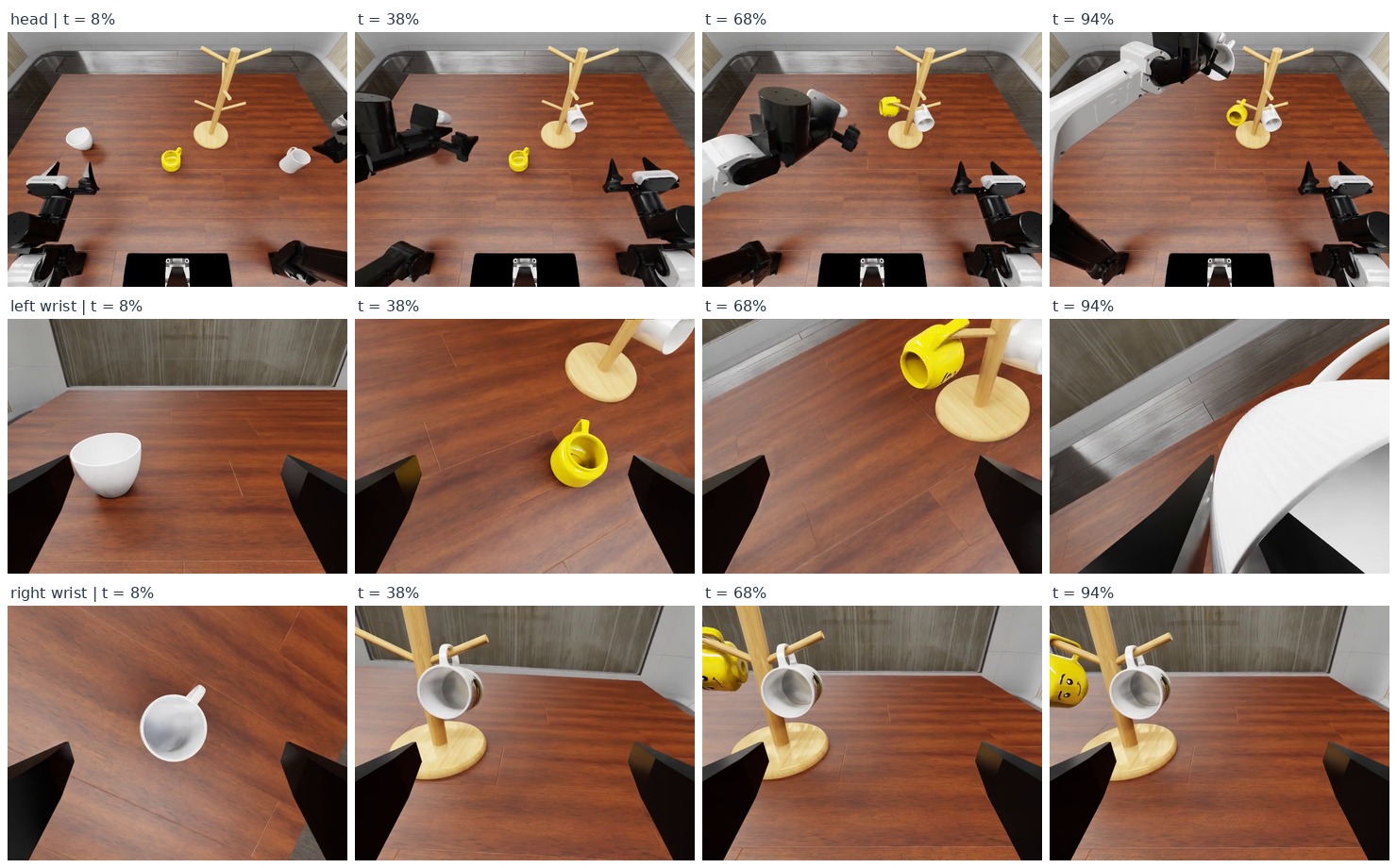}
\caption{\textbf{Sequence 3: mug placement, recording A.}}
\label{fig:appendix-video-3}
\end{figure}
\begin{figure}[H]
\centering\includegraphics[width=.62\textwidth]{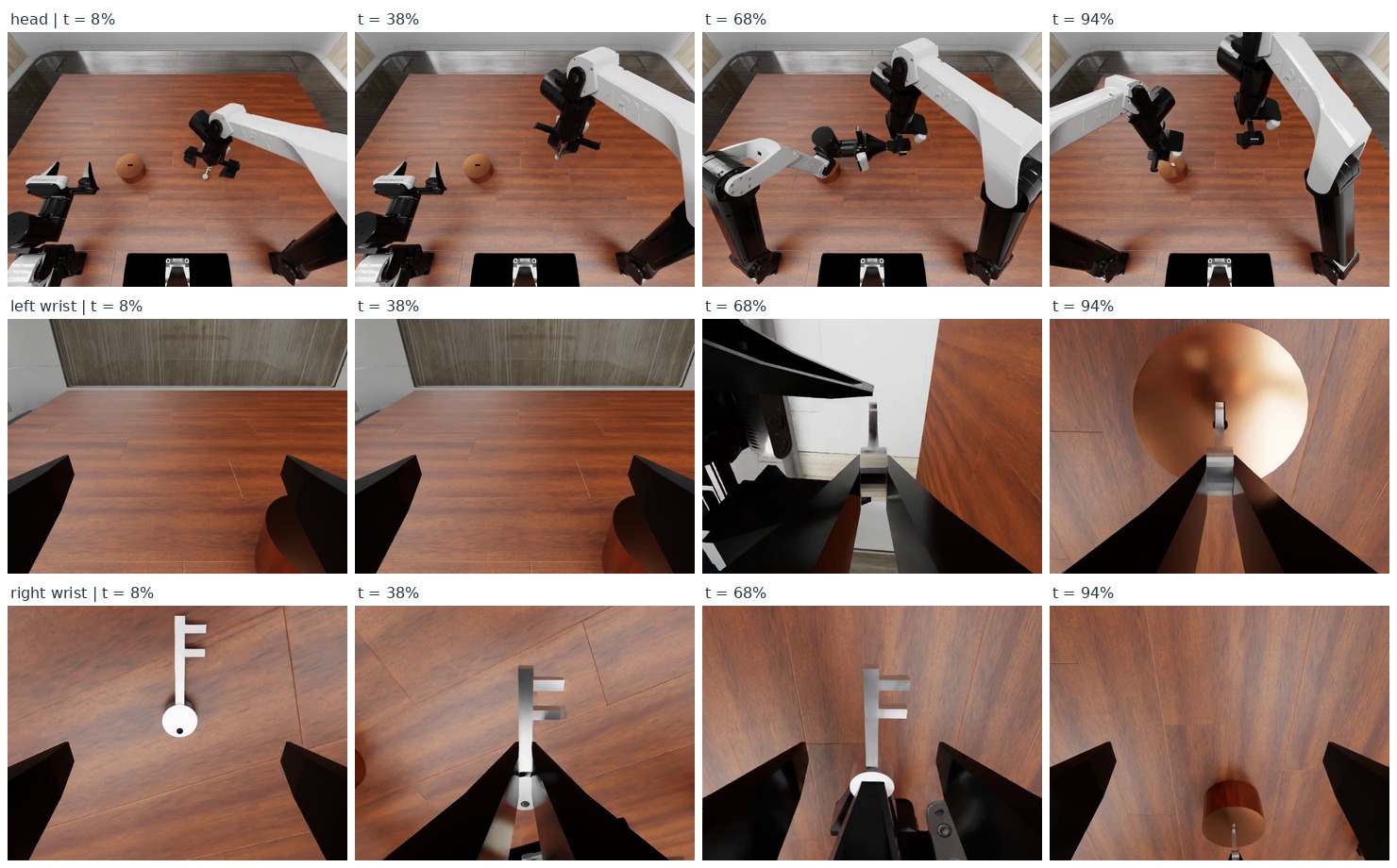}
\caption{\textbf{Sequence 4: mug placement, recording B.}}
\label{fig:appendix-video-4}
\end{figure}
\clearpage
\begin{figure}[H]
\centering\includegraphics[width=.62\textwidth]{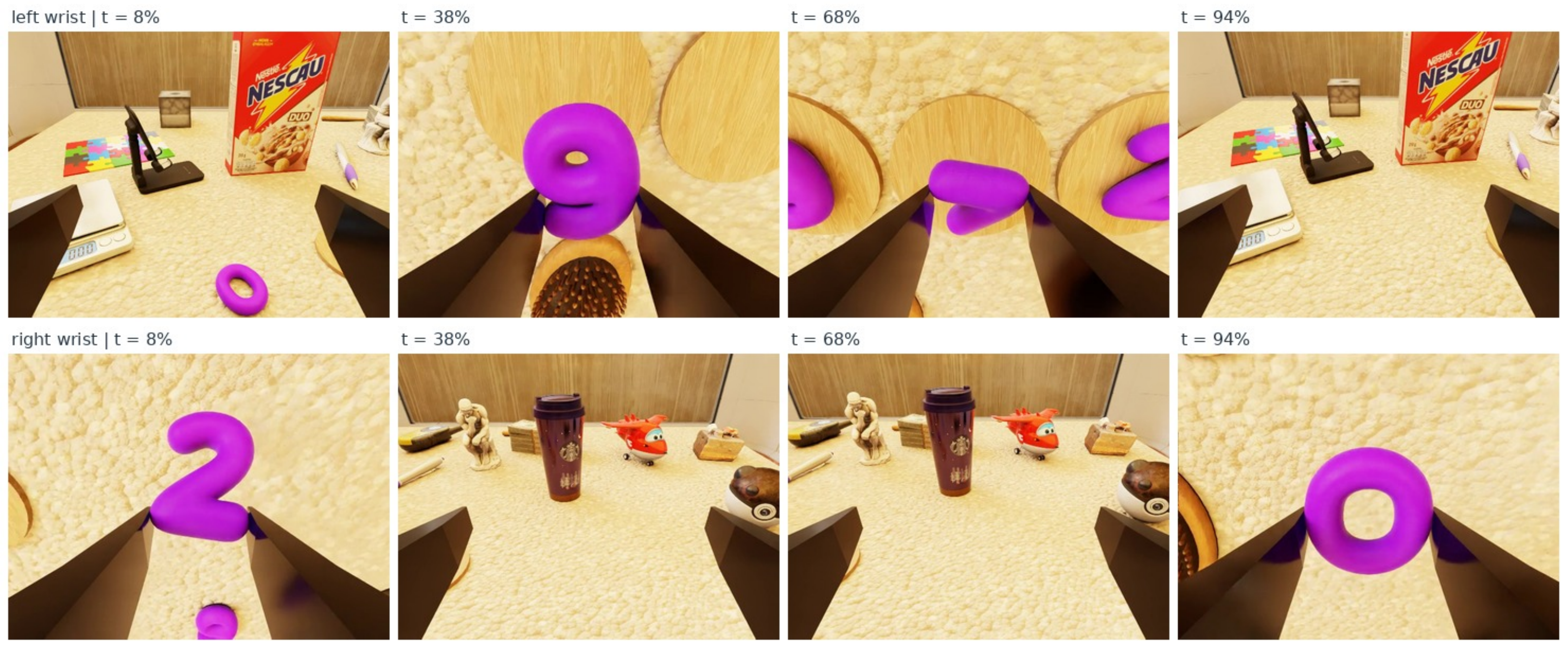}
\caption{\textbf{Sequence 5: digit arrangement.} Wrist views complement the head-camera sequence in Fig.~\ref{fig:complex-workspace}.}
\label{fig:appendix-video-5}
\end{figure}
\begin{figure}[H]
\centering\includegraphics[width=.62\textwidth]{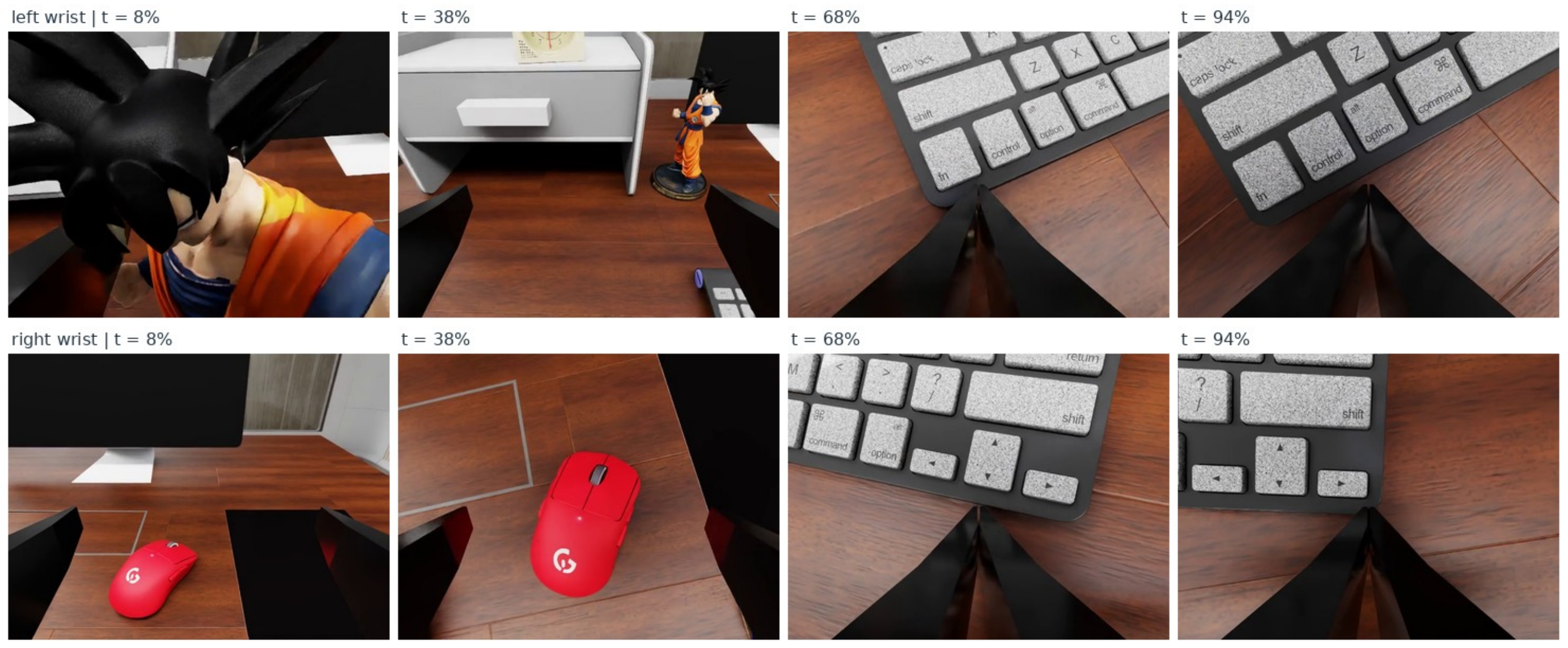}
\caption{\textbf{Sequence 6: desktop organization.} Wrist views complement the head-camera sequence in Fig.~\ref{fig:complex-workspace}.}
\label{fig:appendix-video-6}
\end{figure}
\clearpage
\begin{figure}[H]
\centering\includegraphics[width=.62\textwidth]{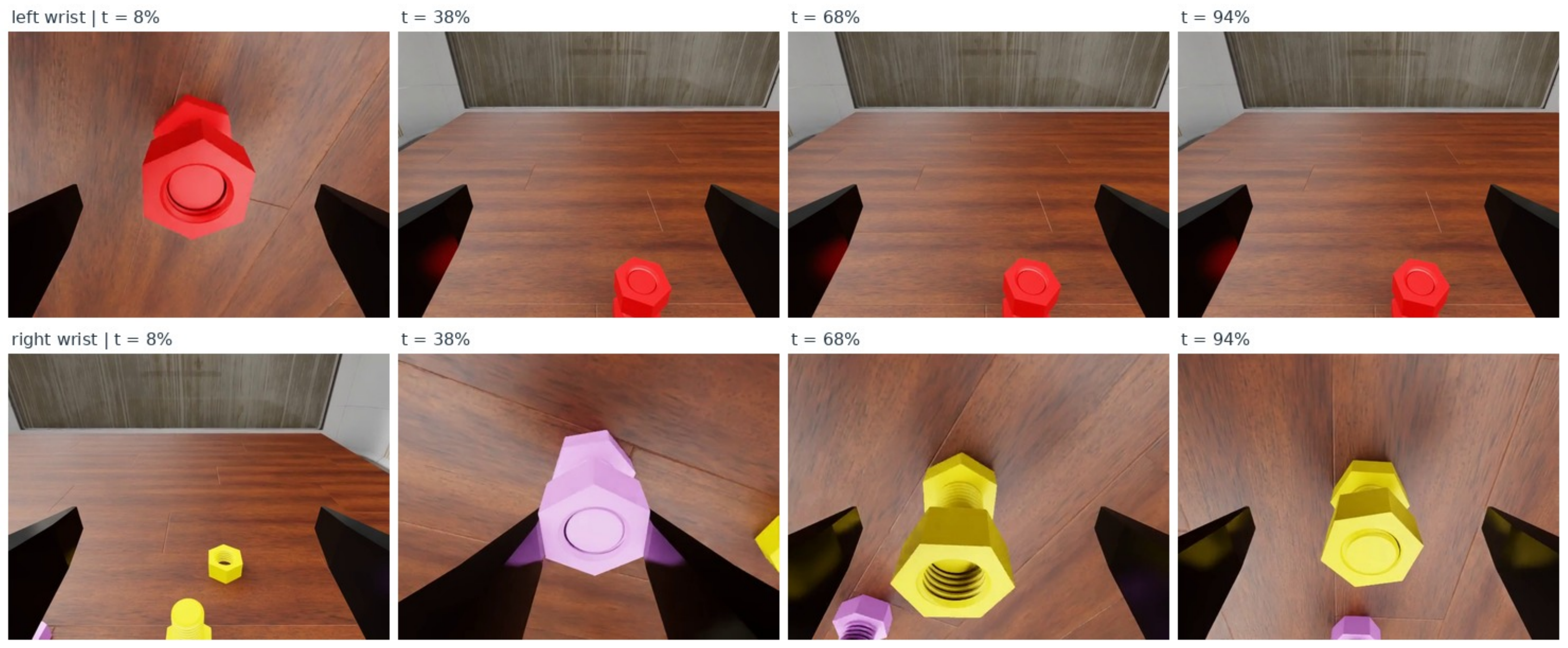}
\caption{\textbf{Sequence 7: threaded-part assembly.} Wrist views show local alignment details, supplementing the overview in Fig.~\ref{fig:contact-support}.}
\label{fig:appendix-video-7}
\end{figure}
\begin{figure}[H]
\centering\includegraphics[width=.62\textwidth]{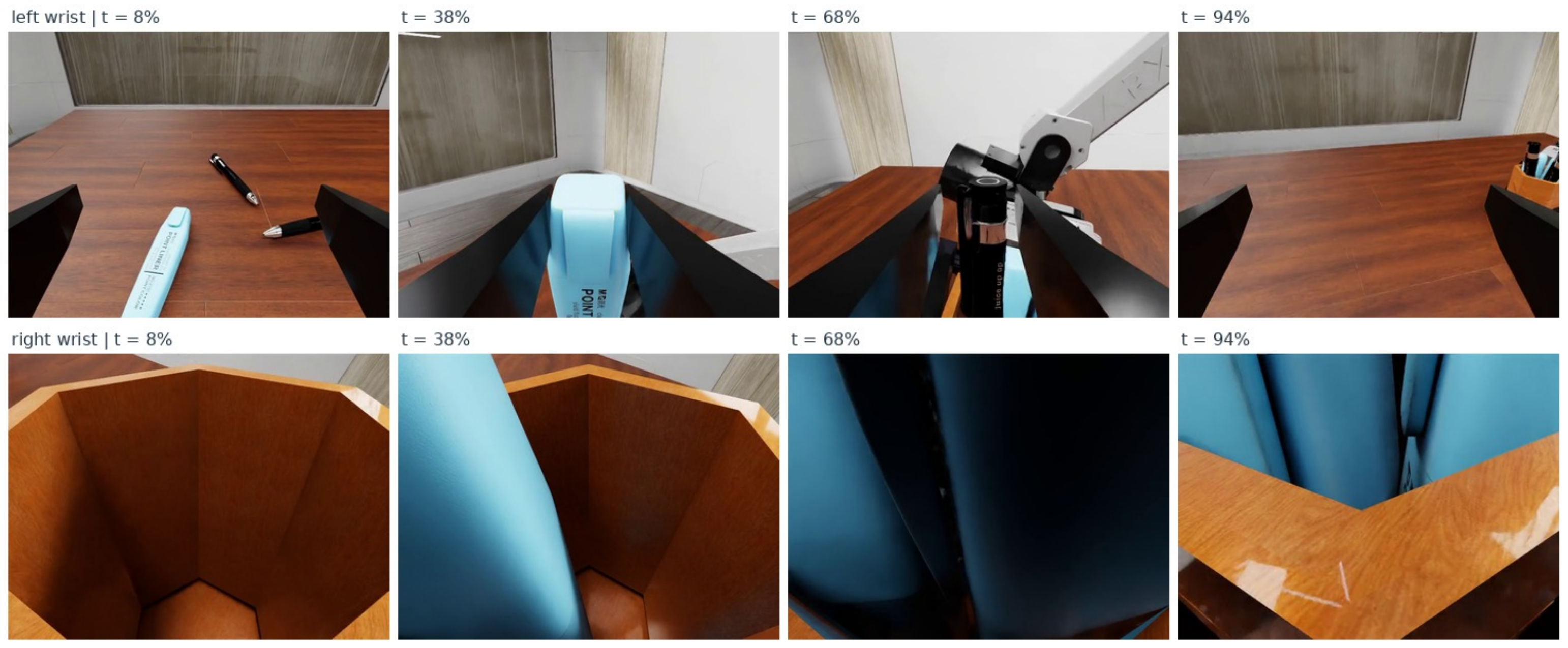}
\caption{\textbf{Sequence 8: holder packing.} Wrist views show support and insertion details, supplementing the head-camera sequence in Fig.~\ref{fig:contact-support}.}
\label{fig:appendix-video-8}
\end{figure}
\endgroup
% END SECTION: appendix_videos
% END SECTION: appendix
\end{document}